%% file: main.tex
\documentclass[10pt,twocolumn,letterpaper]{article}

\usepackage[pagenumbers]{cvpr} 

\input{preamble}
\definecolor{cvprblue}{rgb}{0.21,0.49,0.74}
\usepackage[pagebackref,breaklinks,colorlinks,allcolors=cvprblue]{hyperref}
\usepackage{pifont}
\usepackage{multirow}

\def\confName{CVPR}
\def\confYear{2027}

\title{Temporally Enhanced Global 3D Human Pose Estimation \\ from Radar Point Clouds}

\author{
  Dohee Cho$^{1*}$ \hskip1.6em Daniel Sungho Jung$^{1*}$ \hskip1.6em Kyoung Mu Lee$^{1,2}$ \\
   $^{1}$IPAI, $^{2}$Dept. of ECE \& ASRI, Seoul National University, Korea  \\ 
   {\tt\small \{jdh12245, dqj5182, kyoungmu\}@snu.ac.kr} 
}

\begin{document}
\maketitle
\begingroup
\renewcommand{\thefootnote}{}
\footnotetext{\hspace*{-1.0em}\textsuperscript{*}Equal contribution.}
\endgroup

\input{sec/0_abstract}    
\input{sec/1_introduction}
\input{sec/2_related_works}
\input{sec/3_proposed_method}
\input{sec/4_implementation_details}
\input{sec/5_experiments}
\input{sec/6_conclusion}
\input{sec/X_suppl}

\clearpage

\input{sec/7_llm_statement}

{
    \small
    \bibliographystyle{ieeenat_fullname}
    \bibliography{main}
}

\end{document}

%% file: sec/0_abstract.tex
\begin{abstract}

Understanding human motion from millimeter-wave (mmWave) radar point clouds enables privacy-preserving applications in healthcare and autonomous driving, yet remains challenging due to sparse, noisy observations.
Two major challenges motivate our framework.
First, accurate human localization from radar point clouds is difficult due to low spatial resolution and frequent spurious points, making it challenging to distinguish human and non-human points.
Second, radar point clouds in individual frames provide incomplete human body information due to missing points in body regions caused by radar sensing limitations.
To address these challenges, we propose TEMPER, a temporally enhanced framework for global 3D human pose estimation from radar point clouds.
To tackle human localization, we introduce a human distance token that distinguishes human from non-human radar points and a joint vote clustering module for accurate human pelvis localization.
To complement incomplete per-frame observations, we introduce motion-aligned temporal modeling that leverages temporal context to recover missing human body information across frames.
In addition, building on human localization, we introduce a local--global refinement module that improves local human pose estimation by leveraging global human position information.
As a result, TEMPER achieves state-of-the-art performance in 3D human pose estimation from radar point clouds through accurate human localization and temporal modeling.
Code will be released.

\end{abstract}

%% file: sec/1_introduction.tex
\section{Introduction}
\label{sec:intro}

\input{fig/temper_challenges}

Accurate 3D human pose estimation is essential for monitoring patient recovery and understanding human motion in autonomous driving, as these applications require both body articulation and global human localization.
Millimeter-wave (mmWave) radar enables privacy-preserving human sensing without capturing visible-light imagery and offers robustness under adverse environmental conditions~\cite{chen2023immfusion}.
However, limited spatial resolution and view-dependent radar reflections produce sparse and incomplete observations with missing body regions, while multipath effects and environmental clutter introduce spurious points~\cite{xue2021mmmesh, fan2024diffusion, wang2023human}.
These sensing limitations make it challenging to accurately estimate both human location and articulated body pose from radar point clouds.

Despite these challenges, recent studies have made considerable progress in 3D human pose estimation from radar point clouds.
Existing methods have explored human body priors~\cite{xue2021mmmesh,fan2024diffusion} to improve pose estimation from sparse observations, enhanced radar representations~\cite{chen2023immfusion,fan2026m4human} to extract more informative features, and robust pose estimation~\cite{liang2026wicompass,liang2026wave2body} under noisy observations and distribution shifts.
In addition, several studies have investigated human localization and temporal modeling~\cite{xue2021mmmesh,yang2024mmbat,liang2026wave2body} to improve the accuracy of 3D human pose estimation.
Nevertheless, estimating both global human location and articulated body pose from sparse and noisy radar observations remains challenging.

There are two major challenges in global 3D human pose estimation from radar point clouds.
First, the low spatial resolution and spurious points of radar observations make accurate human localization challenging.
As shown in Figure~\ref{fig:challenges:a}, low-resolution radar points provide limited information about their correspondence to human body regions, while spurious points complicate the identification of human points and the filtering of non-human points.
These ambiguities make it difficult to determine the human location from the spatial distribution of radar points, even when the relative positions of body joints can be accurately estimated.
Consequently, inaccurate pelvis localization leads to global errors across the entire skeleton, which highlights the importance of accurately distinguishing human and non-human points and localizing the human body.
Second, sparse and incomplete observations in individual frames make it difficult to accurately estimate human body pose from a single frame.
Due to the inherent nature of radar reflections, only partial body regions are often captured in an individual frame, as illustrated in Figure~\ref{fig:challenges:b}, leaving insufficient information about unobserved body regions for accurate pose estimation.
Moreover, as shown in Figure~\ref{fig:challenges:b}, observations across multiple frames provide complementary information about different body regions, but human motion causes spatial misalignment of radar points that contain body information across frames, making it difficult to effectively integrate these observations.
Consequently, accurate 3D human pose estimation requires aligning and modeling temporal information across frames to compensate for missing body observations.

To address these challenges, we propose \textbf{TEMPER}, a human-aware spatiotemporal learning framework for absolute 3D human pose estimation from radar point clouds.
TEMPER builds on radar-to-body token translation and connects human-aware localization with motion-guided temporal aggregation.
To improve human localization, we introduce soft human-region learning with adaptive patch grouping.
Alongside geometric reconstruction, a dedicated branch learns continuous targets that encode proximity to the human body, with supervision derived from body meshes only during training.
Adaptive grouping adjusts patch neighborhoods to local point density, allowing these cues to be learned from unevenly distributed observations.
Building on these representations, joint voting and clustering generates pelvis hypotheses by relating radar patches to the predicted relative skeleton.
Each patch--joint pair suggests where the pelvis would lie if the observed patch corresponded to that relative joint.
Local patch--joint evidence and global radar--pose context jointly weight these hypotheses, allowing multiple partial observations to support a consistent pelvis location.
To complement incomplete per-frame observations, we present a motion vector guided attention (MVGA) module that organizes information exchange across frames.
Global spatiotemporal context guides the prediction of patch-wise motion offsets, which establish motion-guided neighborhoods before attention-based aggregation.
The model then combines complementary features within these neighborhoods, accounting for their aligned spatial proximity and temporal separation.
In addition, we introduce local--global refinement that uses the estimated pelvis location and global radar context together with joint-specific body features to refine individual joint coordinates.
This allows localization information to contribute to the correction of the predicted pose.

As a result, TEMPER achieves state-of-the-art performance on M4Human~\cite{fan2026m4human} and mmBody~\cite{chen2022mmbody}.
Our key contributions are as follows:
\begin{itemize}
    \item We propose TEMPER, a human-aware spatiotemporal framework for global 3D human pose estimation from radar point clouds.
    \item We introduce human distance tokens and joint vote clustering for accurate human localization.
    \item We develop motion-vector-guided attention to aggregate complementary radar observations across frames.
    \item We demonstrate state-of-the-art performance on M4Human and mmBody.
\end{itemize}

%% file: fig/temper_challenges.tex
\begin{figure}[t]
\begin{center}
\phantomsubcaption\label{fig:challenges:a}%
\phantomsubcaption\label{fig:challenges:b}%
\includegraphics[width=1.0\linewidth]{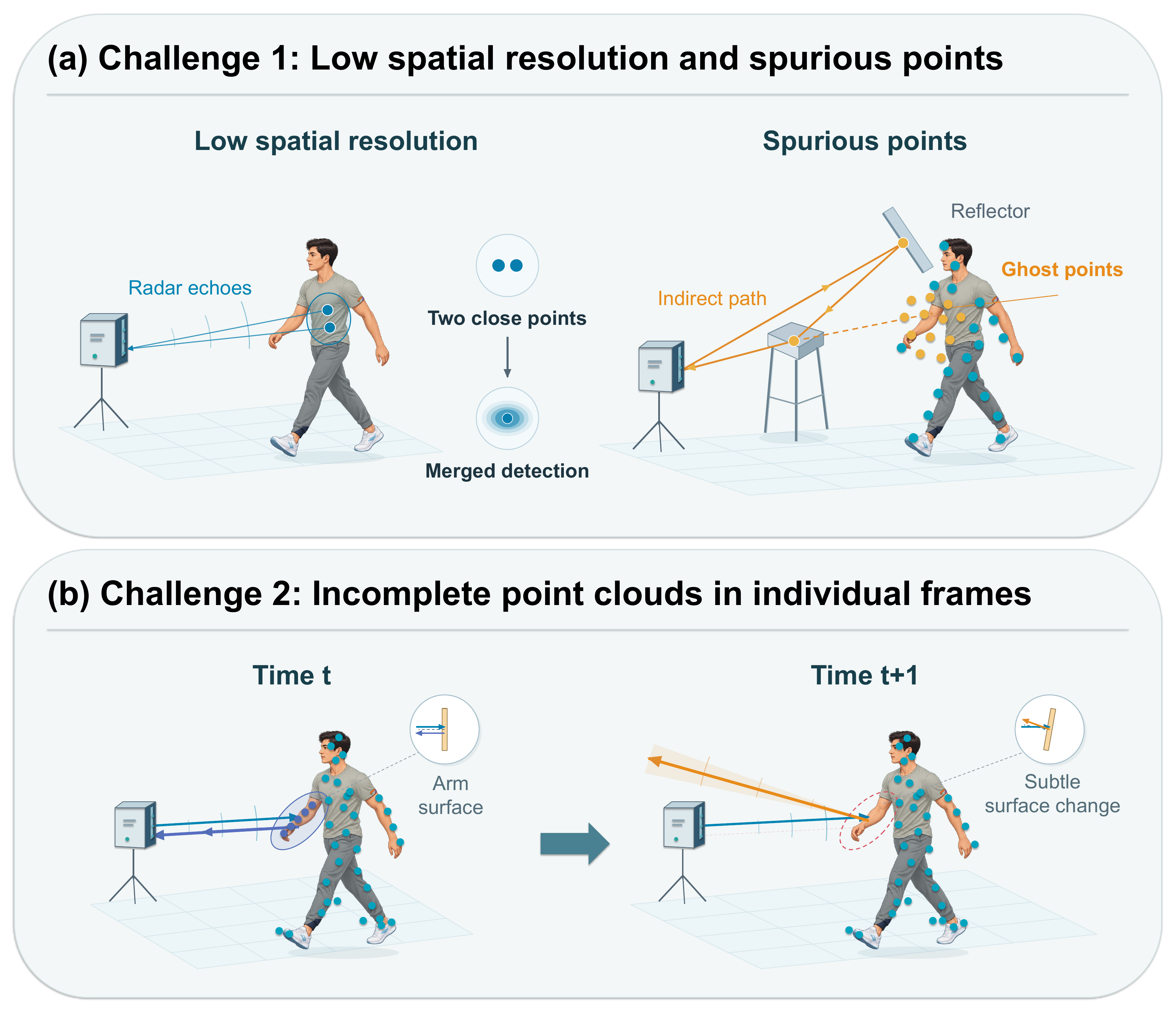}
\end{center}
\vspace{-4mm}
\caption{
\textbf{Main challenges for 3D human pose estimation from radar points.}
(a) Low spatial resolution limits the separation of close points, while reflections introduce spurious points.
(b) Subtle changes in body surface orientation alter radar reflections, leaving individual frames with incomplete body observations.
}
\label{fig:challenges}
\vspace{-0.3cm}
\end{figure}

%% file: sec/2_related_works.tex
\section{Related works}

\noindent\textbf{Radar-based 3D human pose estimation.}
Radar enables privacy-preserving sensing under occlusion~\cite{zhao2018through,zhao2018rf} and adverse weather~\cite{chen2023immfusion,fan2024diffusion}.
RF-Pose~\cite{zhao2018through} uses cross-modal supervision for through-wall 2D pose estimation, while RF-Pose3D~\cite{zhao2018rf} predicts 3D joints through voxel classification.
mmMesh~\cite{xue2021mmmesh} combines body priors and temporal information, mmBaT~\cite{yang2024mmbat} estimates body translation and pose, and mmDiff~\cite{fan2024diffusion} applies diffusion-based estimation to noisy radar data.
ImmFusion~\cite{chen2023immfusion} combines radar and RGB using a Transformer~\cite{vaswani2017attention} and modality masking, while RAPTR~\cite{kato2025raptr} learns multi-view radar features with weak supervision.
RadProPoser~\cite{mueller2026radproposer} estimates joint uncertainty using a VAE~\cite{kingma2014auto} with spectral attention, and RT-Mesh~\cite{fan2026m4human} localizes humans in BEV before mesh prediction.
WiCompass~\cite{liang2026wicompass} addresses distribution shifts through coverage-aware data collection.
Wave2Body~\cite{liang2026wave2body} separately pretrains radar and body representations and connects them through token translation.

\input{fig/temper_overall_pipeline}

\noindent\textbf{Temporal modeling for 3D human pose estimation.}
Temporal modeling compensates for incomplete observations caused by occlusion, noise, and blur.
Transformer-based methods explore spatiotemporal attention~\cite{zheng20213d,vaswani2017attention}, factorized spatial--temporal modeling~\cite{zhang2022mixste}, multiple pose hypotheses~\cite{li2022mhformer}, masked-pose pretraining~\cite{shan2022p}, and frequency-domain modeling~\cite{zhao2023poseformerv2}.
MSTPFormer~\cite{peng2026mstpformer} models joint interactions and trajectories with Mamba~\cite{gu2023mamba}.

%% file: fig/temper_overall_pipeline.tex
\begin{figure*}[t]
\begin{center}
\includegraphics[width=1.0\linewidth]{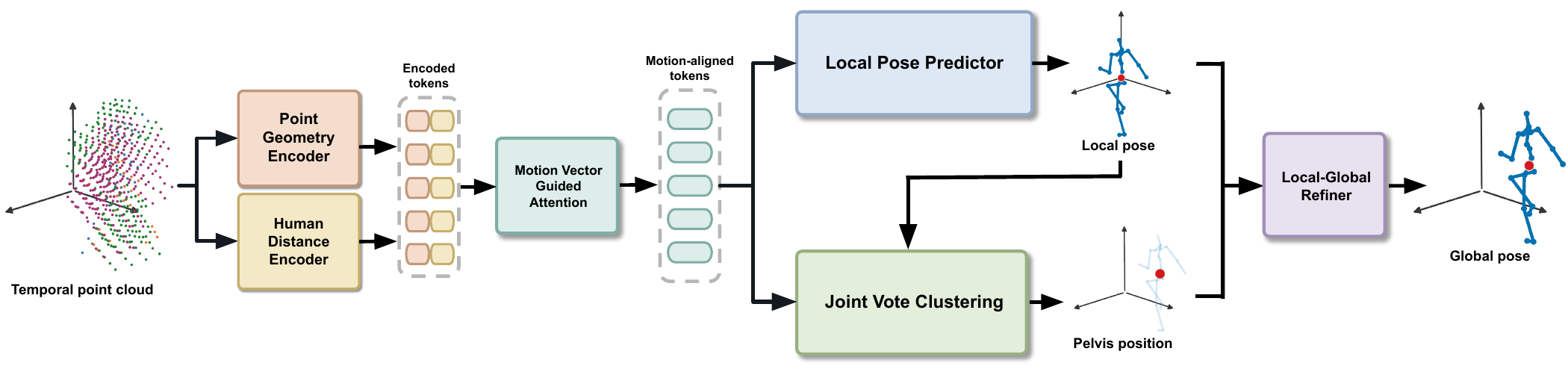}
\end{center}
\vspace{-4mm}
\caption{
\textbf{Overall pipeline of TEMPER.}
Given $T$ radar point clouds~$\{\mathbf{P}_t\}_{t=1}^{T}$, the point geometry encoder and human distance encoder extract encoded tokens, which are concatenated into radar tokens~$\mathbf{Z}_t^{\mathrm{r}}$.
Motion vector guided attention integrates information across frames to produce motion-aligned radar tokens~$\widetilde{\mathbf{Z}}^{\mathrm{r}}$.
The local pose predictor estimates the local pose~$\hat{\mathbf{K}}^\mathrm{L}$ from these tokens.
Joint vote clustering combines the motion-aligned tokens, patch centers, and predicted local pose to estimate the global pelvis position~$\hat{\mathbf{K}}^\mathrm{G}_{\mathrm{root}}$.
Finally, the local--global refiner applies corrections to the initial global pose~$\hat{\mathbf{K}}^\mathrm{G}$, producing the final global pose~$\hat{\mathbf{K}}^{\mathrm{G,ref}}$.
}
\label{fig:pipeline}
\end{figure*}

%% file: sec/3_proposed_method.tex
\section{Method}
\label{sec:method}

\subsection{Preliminary}
\label{subsec:temper_preliminary}
Our architecture builds upon Wave2Body~\cite{liang2026wave2body}, which independently pretrains radar and body representations and connects them through radar-to-body token translation.
Given a radar point cloud~$\mathbf{P}\in\mathbb{R}^{N_{\mathrm{p}}\times(3+C)}$, where $N_{\mathrm{p}}$ and $C$ denote the number of points and radar attributes, respectively, farthest-point sampling~\cite{eldar1997farthest} and K-nearest neighbor~(KNN) grouping construct local patches.
A Point-MAE-style encoder~\cite{pang2023masked} embeds the patches and their center coordinates into radar tokens~$\mathbf{Z}^{\mathrm{r}}\in\mathbb{R}^{N_{\mathrm{r}}\times D_{\mathrm{r}}}$, where $N_{\mathrm{r}}$ and $D_{\mathrm{r}}$ are the token count and feature dimension.
Masked reconstruction pretrains the radar encoder without pose supervision.

For a global pose~$\mathbf{K}^{\mathrm{G}}\in\mathbb{R}^{J\times3}$ with $J$ joints, subtracting the pelvis coordinate~$\mathbf{K}^{\mathrm{G}}_{\mathrm{root}}\in\mathbb{R}^{3}$ from every joint gives the local pose~$\mathbf{K}^{\mathrm{L}}$.
We reuse the pretrained body encoder~$\mathcal{E}_{\mathrm{b}}$, which maps $\mathbf{K}^{\mathrm{L}}$ to continuous embeddings~$\mathbf{Z}_{\mathrm{e}}^{\mathrm{b}}\in\mathbb{R}^{N_{\mathrm{b}}\times D_{\mathrm{b}}}$, where $N_{\mathrm{b}}$ is the number of latent tokens distributed across five anatomical regions and $D_{\mathrm{b}}$ is their dimension.
The body quantizer~$\mathcal{Q}_{\mathrm{b}}$ assigns each embedding to its nearest region-specific codebook entry, and the body decoder~$\mathcal{D}_{\mathrm{b}}$ reconstructs the local pose from the quantized body tokens.
The token translator~$\mathcal{T}$ predicts body embeddings:
\begin{equation}
\begin{gathered}
\hat{\mathbf{Z}}_{\mathrm{e}}^{\mathrm{b}}=\mathcal{T}(\mathbf{Z}^{\mathrm{r}}),\qquad
\hat{\mathbf{Z}}_{\mathrm{q}}^{\mathrm{b}}=\mathcal{Q}_{\mathrm{b}}(\hat{\mathbf{Z}}_{\mathrm{e}}^{\mathrm{b}}),\\
\hat{\mathbf{K}}^{\mathrm{L}}=\mathcal{D}_{\mathrm{b}}(\hat{\mathbf{Z}}_{\mathrm{q}}^{\mathrm{b}}).
\end{gathered}
\label{eq:temper_body_translation}
\end{equation}
Here, hats indicate predictions, and $\hat{\mathbf{Z}}_{\mathrm{q}}^{\mathrm{b}}\in\mathbb{R}^{N_{\mathrm{b}}\times D_{\mathrm{b}}}$ denotes the predicted quantized body tokens.
Wave2Body adds its separately estimated global pelvis to the local pose.

\input{fig/temper_motion_align_pipeline}

\subsection{Model architecture}
\label{subsec:temper_architecture}
Figure~\ref{fig:pipeline} illustrates TEMPER, which estimates a target-frame global pose from $T$ radar point clouds~$\{\mathbf{P}_t\}_{t=1}^{T}$.
The point geometry encoder and human distance encoder produce radar tokens~$\mathbf{Z}^{\mathrm{r}}_t\in\mathbb{R}^{N_{\mathrm{r}}\times (D_{\mathrm{r}}+D_{\mathrm{h}})}$, where $D_{\mathrm{h}}$ refers to human token dimension.
Motion vector guided attention~(MVGA) aggregates temporal observations into motion-aligned tokens~$\widetilde{\mathbf{Z}}^{\mathrm{r}}$.
The local pose predictor estimates $\hat{\mathbf{K}}^{\mathrm{L}}$ using Eq.~\ref{eq:temper_body_translation}, while joint vote clustering~(JVC) estimates the pelvis~$\hat{\mathbf{K}}^{\mathrm{G}}_{\mathrm{root}}$ from these tokens and the local pose.
Their combination yields the initial global pose~$\hat{\mathbf{K}}^{\mathrm{G}}$, which the local--global refiner corrects using localization and body features.

\subsection{Human distance token}
\label{subsec:temper_human_distance}
The human distance encoder in Figure~\ref{fig:pipeline} learns body-proximity information to complement geometric radar features for human localization.

\noindent\textbf{Adaptive radius tokenization.}
To avoid distant observations in fixed-count KNN grouping, we adapt each human-distance patch radius to local point density.
For frame $t$, farthest-point sampling selects $N_{\mathrm{r}}$ patch centers~$\mathbf{c}_{t,n_{\mathrm{r}}}\in\mathbb{R}^{3}$.
Each radius is determined by the distance to the $k$-th nearest point, scaled and bounded by predefined limits.
Each patch retains at most $N_{\mathrm{pp}}$ nearest points, while the point geometry encoder uses KNN neighborhoods at the same centers.

\noindent\textbf{Human distance encoder-decoder.}
Each adaptive patch is embedded by point-wise MLPs and max pooling using center-relative coordinates and radar attributes.
An MLP embeds the center coordinates, and a Transformer~\cite{vaswani2017attention} processes the sum of the patch and center embeddings.
For radar point~$\mathbf{p}_{t,n}\in\mathbb{R}^{3}$ ($n=1,\ldots,N_{\mathrm{p}}$), the source-frame body mesh~$\mathcal{M}_t$ defines the human-distance score:
\begin{equation}
s_{t,n}^{\mathrm{h}}=\exp\!\left(
-\frac{d_{\mathrm{h}}(\mathbf{p}_{t,n},\mathcal{M}_t)}{\sigma_{\mathrm{h}}}
\right).
\label{eq:temper_human_target}
\end{equation}
Here, $d_{\mathrm{h}}$ denotes the shortest distance to the mesh surface (zero inside the body), and $\sigma_{\mathrm{h}}>0$ controls the decay.
During pretraining, both branches use learnable mask tokens; the geometry decoder reconstructs coordinates and attributes, while the human distance decoder predicts coordinates and sigmoid proximity scores.
After pretraining, the encoder outputs are concatenated at shared centers to form $\mathbf{Z}^{\mathrm{r}}_t$.

\subsection{Motion vector guided attention~(MVGA)}
\label{subsec:temper_mvga}
MVGA~(Figure~\ref{fig:motion_align_pipeline}) uses predicted motion to select complementary observations and guide feature aggregation.
Stacking $\{\mathbf{Z}^{\mathrm{r}}_t\}_{t=1}^{T}$ gives $\mathbf{Z}^{\mathrm{r}}_{1:T}\in\mathbb{R}^{N_{\mathrm{rt}}\times (D_{\mathrm{r}}+D_{\mathrm{h}})}$, where $N_{\mathrm{rt}}=T\times N_{\mathrm{r}}$.
Indices $i,j\in\{1,\ldots,N_{\mathrm{rt}}\}$ identify radar tokens in this flattened sequence; token~$\mathbf{z}_i^{\mathrm{r}}$ retains its observed center~$\mathbf{c}_i$ and frame index~$\tau_i\in\{1,\ldots,T\}$.
The set~$\mathcal{I}$ indexes non-padding tokens, including non-human observations.

\noindent\textbf{Motion vector prediction.}
A linear layer~$f_{\mathrm{in}}$ and learnable frame embedding~$\mathbf{e}^{\mathrm{time}}_{\tau_i}$ form the motion feature~$\mathbf{x}_i=f_{\mathrm{in}}(\mathbf{z}_i^{\mathrm{r}})+\mathbf{e}^{\mathrm{time}}_{\tau_i}\in\mathbb{R}^{D_{\mathrm{m}}}$, where $D_{\mathrm{m}}$ is the motion feature dimension.
Stacked motion blocks update the feature matrix~$\mathbf{X}\in\mathbb{R}^{N_{\mathrm{rt}}\times D_{\mathrm{m}}}$.
Within a block, the input feature is:
\begin{equation}
\mathbf{h}_i=\operatorname{LN}(\mathbf{x}_i)+f_{\mathrm{geo}}(\boldsymbol{\eta}_i),
\label{eq:temper_motion_input}
\end{equation}
where $\operatorname{LN}$ is Layer Normalization~\cite{ba2016layer}, and the MLP~$f_{\mathrm{geo}}$ embeds the descriptor~$\boldsymbol{\eta}_i\in\mathbb{R}^{8}$ into $\mathbb{R}^{D_{\mathrm{m}}}$.
The descriptor contains center coordinates and distance from the origin, valid neighbor count divided by $N_{\mathrm{pp}}$, intensity mean and standard deviation, and the square root of coordinate variances, computed from geometry-branch neighbors.
Stacking $\mathbf{h}_i$ gives $\mathbf{H}\in\mathbb{R}^{N_{\mathrm{rt}}\times D_{\mathrm{m}}}$.
The Motion Vector Predictor uses full-window self-attention~$\mathcal{A}_{\mathrm{global}}$ followed by an MLP~$f_{\mathrm{movec}}$:
\begin{equation}
\begin{gathered}
\mathbf{H}^{\mathrm{ctx}}=\mathcal{A}_{\mathrm{global}}(\mathbf{H}),\\
\mathbf{m}_i=m_{\max}\tanh\!\left(f_{\mathrm{movec}}(\mathbf{h}^{\mathrm{ctx}}_i)\right).
\end{gathered}
\label{eq:temper_motion_context}
\end{equation}
Here, $\mathcal{A}_{\mathrm{global}}$ denotes self-attention with residual connections and an FFN, while $f_{\mathrm{movec}}$ is a two-layer MLP with GELU~\cite{hendrycks2016gaussian}.
The predicted motion~$\mathbf{m}_i\in\mathbb{R}^{3}$ represents per-frame displacement bounded by $m_{\max}$.

For candidate token~$\mathbf{z}_j^{\mathrm{r}}$, we compute a motion-guided reference position and squared distance:
\begin{equation}
\begin{gathered}
\mathbf{c}_{i\rightarrow j}=\mathbf{c}_i+(\tau_j-\tau_i)\mathbf{m}_i,\\
d_{ij}=\|\mathbf{c}_{i\rightarrow j}-\mathbf{c}_j\|_2^2.
\end{gathered}
\label{eq:temper_motion_distance}
\end{equation}
The reference~$\mathbf{c}_{i\rightarrow j}$ predicts the query center at candidate frame~$\tau_j$; $\tau_j-\tau_i$ is their signed frame-index difference.
The motion-guided neighborhood~$\mathcal{N}^{\mathrm{mot}}_i\subseteq\mathcal{I}$ contains the indices of up to $N_{\mathrm{nbr}}$ candidates with the smallest $d_{ij}$, where $N_{\mathrm{nbr}}$ is the neighbor-count limit.
Candidates include all valid tokens across the window, not pre-matched body parts.

\input{fig/temper_jvc_pipeline}

\noindent\textbf{Motion-guided feature aggregation~(MGFA).}
The aggregation pathway uses $\mathbf{H}$, rather than $\mathbf{H}^{\mathrm{ctx}}$, to compute queries~$\mathbf{q}_i=\mathbf{W}_{\mathrm{q}}\mathbf{h}_i$, keys~$\mathbf{k}_j=\mathbf{W}_{\mathrm{k}}\mathbf{h}_j$, and values~$\mathbf{v}_j=\mathbf{W}_{\mathrm{v}}\mathbf{h}_j$.
The matrices~$\mathbf{W}_{\mathrm{q}},\mathbf{W}_{\mathrm{k}},\mathbf{W}_{\mathrm{v}}\in\mathbb{R}^{D_{\mathrm{h}}\times D_{\mathrm{m}}}$ are linear-layer weights; $D_{\mathrm{h}}$ is the feature dimension per head, whose index is omitted.
Attention combines feature similarity with the distance bias and temporal bias shown in Figure~\ref{fig:motion_align_pipeline}:
\begin{equation}
\begin{gathered}
e_{ij}=\frac{\mathbf{q}_i^{\top}\mathbf{k}_j}{\sqrt{D_{\mathrm{h}}}}
-\frac{d_{ij}}{\beta_{\mathrm{d}}}-\lambda_{\mathrm{t}}|\tau_j-\tau_i|,\\
\mathbf{a}_i=\sum_{j\in\mathcal{N}^{\mathrm{mot}}_i}
\operatorname*{softmax}_{j\in\mathcal{N}^{\mathrm{mot}}_i}(e_{ij})\mathbf{v}_j.
\end{gathered}
\label{eq:temper_temporal_attention}
\end{equation}
Here, $\beta_{\mathrm{d}}>0$ and $\lambda_{\mathrm{t}}\geq0$ control spatial and temporal penalties, while softmax is restricted to $\mathcal{N}^{\mathrm{mot}}_i$.
Motion vectors are learned without motion supervision through the differentiable distance bias.
Aggregated features undergo linear projection, residual connections, and an FFN.
Each block updates motion vectors and neighborhoods, producing motion-aligned tokens~$\widetilde{\mathbf{Z}}^{\mathrm{r}}\in\mathbb{R}^{N_{\mathrm{rt}}\times D_{\mathrm{m}}}$ with original centers retained for JVC.

\subsection{Joint vote clustering~(JVC)}
\label{subsec:temper_jvc}
JVC~(Figure~\ref{fig:jvc_pipeline}) weights and clusters pelvis candidates from patch--joint associations.

\noindent\textbf{Local-global feature fusion.}
The patch encoder~$f_{\mathrm{patch}}$ and joint encoder~$f_{\mathrm{joint}}$, implemented as MLPs, produce patch and joint features:
\begin{equation}
\begin{gathered}
\mathbf{f}^{\mathrm{patch}}_i=f_{\mathrm{patch}}\!\left(
\operatorname{Concat}(\widetilde{\mathbf{z}}^{\mathrm{r}}_i,\mathbf{c}_i)\right),\\
\mathbf{f}^{\mathrm{joint}}_{n_{\mathrm{j}}}=f_{\mathrm{joint}}(\hat{\mathbf{k}}^{\mathrm{L}}_{n_{\mathrm{j}}})
+\mathbf{e}^{\mathrm{joint}}_{n_{\mathrm{j}}}.
\end{gathered}
\label{eq:temper_jvc_encoding}
\end{equation}
Here, $i\in\mathcal{I}$ and $n_{\mathrm{j}}=1,\ldots,J$ index tokens and joints, respectively.
Both features have dimension $D_{\mathrm{v}}$, while the learnable embedding~$\mathbf{e}^{\mathrm{joint}}_{n_{\mathrm{j}}}$ encodes joint identity.

In the local branch, linear layers produce the projected patch and joint features~($P$ and $J$ in Figure~\ref{fig:jvc_pipeline}):
\begin{equation}
\begin{gathered}
\mathbf{f}^{\mathrm{P,L}}_i=\mathbf{W}^{\mathrm{L}}_{\mathrm{p}}\mathbf{f}^{\mathrm{patch}}_i,\\
\mathbf{f}^{\mathrm{J,L}}_{n_{\mathrm{j}}}=\mathbf{W}^{\mathrm{L}}_{\mathrm{j}}\mathbf{f}^{\mathrm{joint}}_{n_{\mathrm{j}}}.
\end{gathered}
\end{equation}
The weights~$\mathbf{W}^{\mathrm{L}}_{\mathrm{p}},\mathbf{W}^{\mathrm{L}}_{\mathrm{j}}\in\mathbb{R}^{D_{\mathrm{v}}\times D_{\mathrm{v}}}$ retain the feature width.
Their scaled dot product gives pair compatibility~$\chi^{\mathrm{L}}_{i,n_{\mathrm{j}}}$; adding the reliability head output yields the pair score~$\ell^{\mathrm{L}}_{i,n_{\mathrm{j}}}$:
\begin{equation}
\begin{gathered}
\chi^{\mathrm{L}}_{i,n_{\mathrm{j}}}=
\frac{(\mathbf{f}^{\mathrm{P,L}}_i)^{\top}\mathbf{f}^{\mathrm{J,L}}_{n_{\mathrm{j}}}}{\sqrt{D_{\mathrm{v}}}},\\
\ell^{\mathrm{L}}_{i,n_{\mathrm{j}}}=\chi^{\mathrm{L}}_{i,n_{\mathrm{j}}}
+\mathbf{W}^{\mathrm{L}}_{\mathrm{rel}}\mathbf{f}^{\mathrm{patch}}_i.
\end{gathered}
\label{eq:temper_local_evidence}
\end{equation}
The reliability head produces a patch-dependent logit shared across joints without separate supervision.

\input{fig/sota_qual_comparison}

For the global branch, let $\mathbf{F}^{\mathrm{patch}}$ collect the valid patch features, with pooled vectors~$\mathbf{g}_{\mathrm{p}}=\operatorname{MeanPool}(\mathbf{F}^{\mathrm{patch}})$ and $\mathbf{g}_{\mathrm{p}}^{\max}=\operatorname{MaxPool}(\mathbf{F}^{\mathrm{patch}})$ in $\mathbb{R}^{D_{\mathrm{v}}}$.
MeanPool and MaxPool operate channel-wise over valid patches.
The global context is:
\begin{equation}
\mathbf{g}_{\mathrm{v}}=f_{\mathrm{ctx}}\!\left(
\operatorname{Concat}(\mathbf{g}_{\mathrm{p}},\mathbf{g}_{\mathrm{p}}^{\max},f_{\mathrm{pose}}(\hat{\mathbf{K}}^{\mathrm{L}}))\right),
\label{eq:temper_global_evidence}
\end{equation}
where the MLPs~$f_{\mathrm{pose}}$ and $f_{\mathrm{ctx}}$ encode the joint-ordered local pose and concatenated features, respectively, into $D_{\mathrm{v}}$-dimensional vectors.
The modulation parameter generator applies separate linear layers to $\mathbf{g}_{\mathrm{v}}$, producing patch parameters~$\boldsymbol{\gamma}_{\mathrm{p}},\boldsymbol{\beta}_{\mathrm{p}}$ and joint parameters~$\boldsymbol{\gamma}_{\mathrm{j}},\boldsymbol{\beta}_{\mathrm{j}}$, all in $\mathbb{R}^{D_{\mathrm{v}}}$.
The channel-wise modulators compute:
\begin{equation}
\begin{gathered}
\overline{\mathbf{f}}^{\mathrm{patch}}_i=\operatorname{LN}\!\left(
\mathbf{f}^{\mathrm{patch}}_i\odot(1+\tanh\boldsymbol{\gamma}_{\mathrm{p}})+\boldsymbol{\beta}_{\mathrm{p}}\right),\\
\overline{\mathbf{f}}^{\mathrm{joint}}_{n_{\mathrm{j}}}=\operatorname{LN}\!\left(
\mathbf{f}^{\mathrm{joint}}_{n_{\mathrm{j}}}\odot(1+\tanh\boldsymbol{\gamma}_{\mathrm{j}})+\boldsymbol{\beta}_{\mathrm{j}}\right),
\end{gathered}
\label{eq:temper_jvc_modulation}
\end{equation}
where $\odot$ denotes element-wise multiplication and each sample's modulation parameters are shared across its patches or joints.
Separate global-branch linear layers yield:
\begin{equation}
\begin{gathered}
\mathbf{f}^{\mathrm{P,G}}_i=\mathbf{W}^{\mathrm{G}}_{\mathrm{p}}\overline{\mathbf{f}}^{\mathrm{patch}}_i,\\
\mathbf{f}^{\mathrm{J,G}}_{n_{\mathrm{j}}}=\mathbf{W}^{\mathrm{G}}_{\mathrm{j}}\overline{\mathbf{f}}^{\mathrm{joint}}_{n_{\mathrm{j}}}.
\end{gathered}
\end{equation}
Using the projected features~$\mathbf{f}^{\mathrm{P,G}}_i,\mathbf{f}^{\mathrm{J,G}}_{n_{\mathrm{j}}}\in\mathbb{R}^{D_{\mathrm{v}}}$, global pair compatibility and pair scores are:
\begin{equation}
\begin{gathered}
\chi^{\mathrm{G}}_{i,n_{\mathrm{j}}}=
\frac{(\mathbf{f}^{\mathrm{P,G}}_i)^{\top}\mathbf{f}^{\mathrm{J,G}}_{n_{\mathrm{j}}}}{\sqrt{D_{\mathrm{v}}}},\\
\ell^{\mathrm{G}}_{i,n_{\mathrm{j}}}=\chi^{\mathrm{G}}_{i,n_{\mathrm{j}}}
+\mathbf{W}^{\mathrm{G}}_{\mathrm{rel}}\overline{\mathbf{f}}^{\mathrm{patch}}_i.
\end{gathered}
\label{eq:temper_global_modulation}
\end{equation}
The global weights~$\mathbf{W}^{\mathrm{G}}_{\mathrm{p}},\mathbf{W}^{\mathrm{G}}_{\mathrm{j}},\mathbf{W}^{\mathrm{G}}_{\mathrm{rel}}$ match the local dimensions but are learned independently.
Local probabilities normalize local pair scores over all valid patch--joint pairs:
\begin{equation}
\pi^{\mathrm{L}}_{i,n_{\mathrm{j}}}=
\frac{\exp(\ell^{\mathrm{L}}_{i,n_{\mathrm{j}}})}
{\sum_{u\in\mathcal{I}}\sum_{v=1}^{J}\exp(\ell^{\mathrm{L}}_{u,v})}.
\label{eq:temper_local_probability}
\end{equation}
Global probabilities use the same normalization domain:
\begin{equation}
\pi^{\mathrm{G}}_{i,n_{\mathrm{j}}}=
\frac{\exp(\ell^{\mathrm{G}}_{i,n_{\mathrm{j}}})}
{\sum_{u\in\mathcal{I}}\sum_{v=1}^{J}\exp(\ell^{\mathrm{G}}_{u,v})}.
\label{eq:temper_global_probability}
\end{equation}
Here, $u$ and $v$ sum over patch and joint indices, respectively.
Probability fusion combines the two distributions:
\begin{equation}
\pi_{i,n_{\mathrm{j}}}=(1-\alpha)\pi^{\mathrm{L}}_{i,n_{\mathrm{j}}}
+\alpha\pi^{\mathrm{G}}_{i,n_{\mathrm{j}}},
\label{eq:temper_probability_fusion}
\end{equation}
where the MLP~$f_{\mathrm{gate}}$ predicts the sample-wise gate~$\alpha=\operatorname{sigmoid}(f_{\mathrm{gate}}(\mathbf{g}_{\mathrm{v}}))\in(0,1)$.
The fused probability~$\pi_{i,n_{\mathrm{j}}}$ weights the corresponding pelvis candidate.

\noindent\textbf{Pelvis candidate generation.}
Pairing patch center~$\mathbf{c}_i$ with local joint~$\hat{\mathbf{k}}^{\mathrm{L}}_{n_{\mathrm{j}}}$ yields the pelvis candidate:
\begin{equation}
\mathbf{r}_{i,n_{\mathrm{j}}}=\mathbf{c}_i-\hat{\mathbf{k}}^{\mathrm{L}}_{n_{\mathrm{j}}}\in\mathbb{R}^{3}.
\label{eq:temper_pelvis_votes}
\end{equation}
Each valid center generates $J$ candidates, avoiding a hard joint assignment for ambiguous radar observations.

\noindent\textbf{Candidate vote clustering.}
Voting \& clustering initializes $\mathbf{r}^{(0)}$ as the probability-weighted mean of pelvis candidates.
Each update reweights candidates using a Gaussian kernel centered at the current estimate and recomputes their weighted mean.
After $S$ updates with bandwidth~$h_{\mathrm{c}}>0$, an MLP~$f_{\mathrm{root}}$ predicts a pelvis residual:
\begin{equation}
\hat{\mathbf{K}}^{\mathrm{G}}_{\mathrm{root}}=\mathbf{r}^{(S)}+
 f_{\mathrm{root}}\!\left(\operatorname{Concat}(\mathbf{g}_{\mathrm{p}},\mathbf{g}_{\mathrm{j}},\mathbf{r}^{(S)})\right),
\label{eq:temper_pelvis_correction}
\end{equation}
where $\mathbf{g}_{\mathrm{j}}=\operatorname{MeanPool}(\mathbf{F}^{\mathrm{joint}})\in\mathbb{R}^{D_{\mathrm{v}}}$ averages the joint features~$\mathbf{F}^{\mathrm{joint}}=\{\mathbf{f}^{\mathrm{joint}}_{n_{\mathrm{j}}}\}_{n_{\mathrm{j}}=1}^{J}$.
The mean/max patch features are pooled before channel-wise modulation.

\subsection{Local--global refinement}
\label{subsec:temper_refinement}
The Local--global refiner in Figure~\ref{fig:pipeline} corrects the initial global pose using shared localization information and joint-specific body features.
MLPs~$f_{\mathrm{pool}}$ and $f_{\mathrm{pelvis}}$ encode $\operatorname{Concat}(\mathbf{g}_{\mathrm{p}},\mathbf{g}_{\mathrm{p}}^{\max})$ and $\hat{\mathbf{K}}^{\mathrm{G}}_{\mathrm{root}}$ into features~$\mathbf{h}_{\mathrm{pool}},\mathbf{h}_{\mathrm{pelvis}}\in\mathbb{R}^{D_{\mathrm{ref}}}$, where $D_{\mathrm{ref}}$ is the refinement width.
An MLP~$f_{\mathrm{global}}$ combines them into the shared global feature:
\begin{equation}
\mathbf{g}_{\mathrm{ref}}=f_{\mathrm{global}}\!\left(
\operatorname{Concat}(\mathbf{h}_{\mathrm{pool}},\mathbf{h}_{\mathrm{pelvis}})\right)
\in\mathbb{R}^{D_{\mathrm{ref}}}.
\label{eq:temper_refinement_context}
\end{equation}
For local body information, an MLP~$f_{\mathrm{query}}$ and refiner-specific joint embedding~$\mathbf{e}^{\mathrm{ref}}_{n_{\mathrm{j}}}\in\mathbb{R}^{D_{\mathrm{ref}}}$ form the query~$\mathbf{q}^{\mathrm{ref}}_{n_{\mathrm{j}}}=f_{\mathrm{query}}(\hat{\mathbf{k}}^{\mathrm{L}}_{n_{\mathrm{j}}})+\mathbf{e}^{\mathrm{ref}}_{n_{\mathrm{j}}}$.
A linear layer~$f_{\mathrm{body}}$ maps the quantized body tokens to the body memory~$\mathbf{B}_{\mathrm{ref}}=f_{\mathrm{body}}(\hat{\mathbf{Z}}_{\mathrm{q}}^{\mathrm{b}})\in\mathbb{R}^{N_{\mathrm{b}}\times D_{\mathrm{ref}}}$.
The joint-specific local feature is:
\begin{equation}
\mathbf{l}_{n_{\mathrm{j}}}=\operatorname{LN}\!\left(
\mathbf{q}^{\mathrm{ref}}_{n_{\mathrm{j}}}+\operatorname{MHA}(\mathbf{q}^{\mathrm{ref}}_{n_{\mathrm{j}}},\mathbf{B}_{\mathrm{ref}},\mathbf{B}_{\mathrm{ref}})\right),
\label{eq:temper_refinement_attention}
\end{equation}
where $\operatorname{MHA}$ denotes multi-head cross-attention with query, key, and value arguments, and $\mathbf{l}_{n_{\mathrm{j}}}\in\mathbb{R}^{D_{\mathrm{ref}}}$.
An MLP~$f_{\mathrm{coord}}$ combines the local and global features to correct each initial global joint~$\hat{\mathbf{k}}^{\mathrm{G}}_{n_{\mathrm{j}}}$:
\begin{equation}
\begin{gathered}
\Delta\mathbf{k}_{n_{\mathrm{j}}}=f_{\mathrm{coord}}\!\left(
\operatorname{Concat}(\mathbf{l}_{n_{\mathrm{j}}},\mathbf{g}_{\mathrm{ref}})\right),\\
\hat{\mathbf{k}}^{\mathrm{G,ref}}_{n_{\mathrm{j}}}=\hat{\mathbf{k}}^{\mathrm{G}}_{n_{\mathrm{j}}}+\Delta\mathbf{k}_{n_{\mathrm{j}}}.
\end{gathered}
\label{eq:temper_final_pose}
\end{equation}
The residual~$\Delta\mathbf{k}_{n_{\mathrm{j}}}\in\mathbb{R}^{3}$ corrects all joints, including the pelvis.
Stacking the coordinates gives $\hat{\mathbf{K}}^{\mathrm{G,ref}}\in\mathbb{R}^{J\times3}$; body tokens are not updated or re-decoded.

\subsection{Loss functions}
\label{subsec:temper_losses}
\noindent\textbf{Radar point pretraining.}
Both radar encoder--decoder branches are jointly pretrained with
\begin{equation}
\mathcal{L}_{\mathrm{rad}}=
\mathcal{L}^{\mathrm{geo}}_{\mathrm{xyz}}+
\mathcal{L}^{\mathrm{dist}}_{\mathrm{xyz}}+
\lambda_{\mathrm{a}}\mathcal{L}_{\mathrm{attr}}+
\lambda_{\mathrm{h}}\mathcal{L}_{\mathrm{human}}.
\label{eq:temper_radar_objective}
\end{equation}
The coordinate losses use bidirectional nearest-neighbor Euclidean distances, while $\mathcal{L}_{\mathrm{attr}}$ and $\mathcal{L}_{\mathrm{human}}$ use MSE, the latter after bidirectional coordinate matching.
The weights~$\lambda_{\mathrm{a}},\lambda_{\mathrm{h}}$ balance losses over valid masked patches.

\noindent\textbf{Human pose estimation.}
With both radar encoders and the body tokenizer frozen, we jointly train MVGA, the translator~$\mathcal{T}$, and JVC:
\begin{equation}
\mathcal{L}_{\mathrm{joint}}=\lambda_{\mathrm{z}}\mathcal{L}_{\mathrm{latent}}
+\lambda_{\mathrm{b}}\mathcal{L}_{\mathrm{local}}
+\lambda_{\mathrm{r}}\mathcal{L}_{\mathrm{pelvis}}.
\label{eq:temper_joint_objective}
\end{equation}
The three MSE terms supervise predicted body embeddings, local pose, and pelvis position, respectively, with fixed weights~$\lambda_{\mathrm{z}},\lambda_{\mathrm{b}},\lambda_{\mathrm{r}}$.
Pelvis-loss gradients propagate through both JVC inputs via the frozen decoder and straight-through quantizer, without an additional initial-global-pose loss.

\noindent\textbf{Local-global refinement.}
We then freeze the preceding estimator and train only the refiner with
\begin{equation}
\mathcal{L}_{\mathrm{ref}}=\operatorname{MSE}(\hat{\mathbf{K}}^{\mathrm{G,ref}},\mathbf{K}^{\mathrm{G}}).
\label{eq:temper_refinement_objective}
\end{equation}
All MSE terms average scalar entries; un-hatted poses denote ground truth.
Model configurations and reconstruction details are provided in the supplementary material.

\input{tab/abl_distance_token}

\input{tab/abl_temporal}

\input{tab/abl_root}

%% file: fig/temper_motion_align_pipeline.tex
\begin{figure*}[t]
\begin{center}
\includegraphics[width=1.0\linewidth]{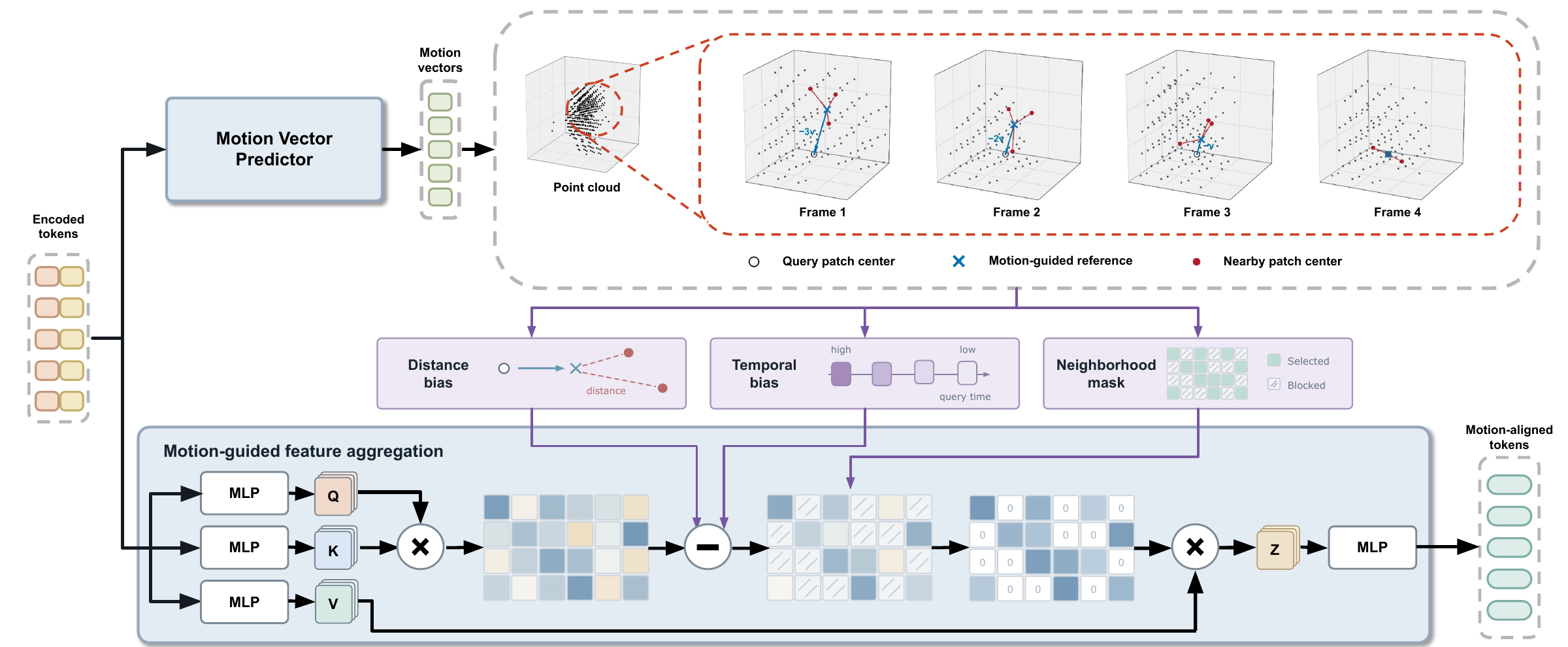}
\end{center}
\vspace{-4mm}
\caption{
\textbf{Module architecture of motion vector guided attention.}
From radar tokens~$\mathbf{Z}_{1:T}^{\mathrm{r}}$, the motion vector predictor estimates motion vectors~$\mathbf{m}_i$ to construct reference positions~$\mathbf{c}_{i\rightarrow j}$ and neighborhoods~$\mathcal{N}_i^{\mathrm{mot}}$.
Motion-guided feature aggregation combines query--key similarity with distance and temporal biases, restricting attention to these neighborhoods to produce motion-aligned tokens~$\widetilde{\mathbf{Z}}^{\mathrm{r}}$.
}
\label{fig:motion_align_pipeline}
\end{figure*}

%% file: fig/temper_jvc_pipeline.tex
\begin{figure*}[t]
\begin{center}
\includegraphics[width=1.0\linewidth]{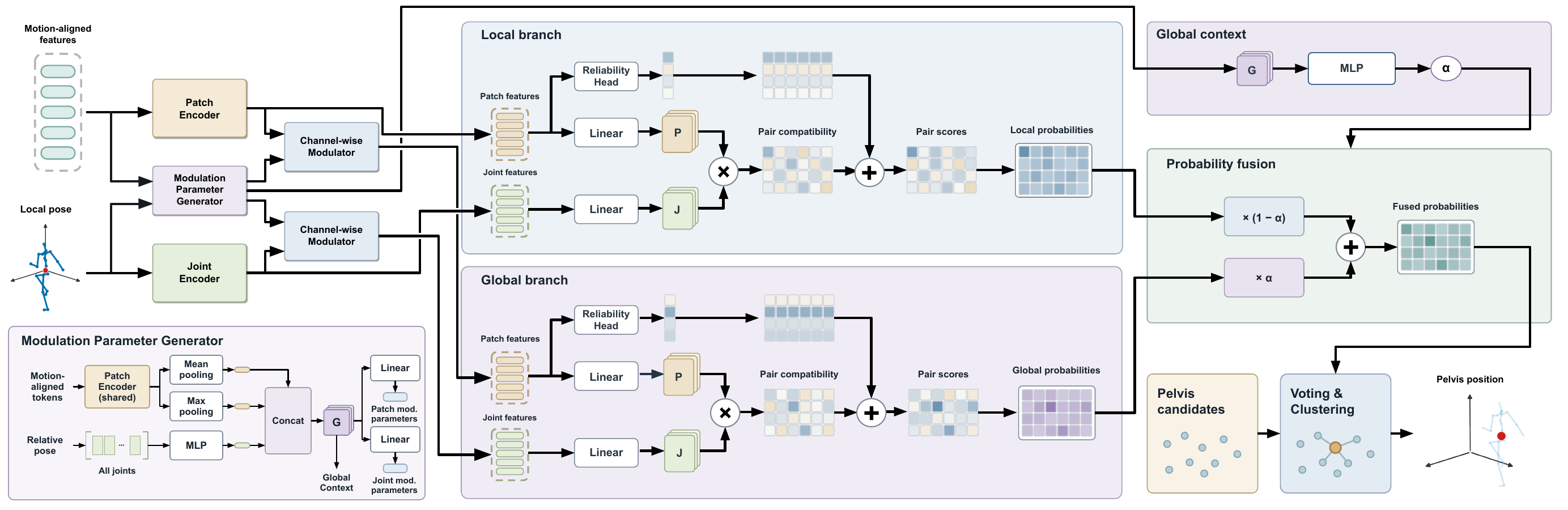}
\end{center}
\vspace{-4mm}
\caption{
\textbf{Module architecture of joint vote clustering.}
Patch and joint encoders process motion-aligned tokens~$\widetilde{\mathbf{Z}}^{\mathrm{r}}$ with centers~$\mathbf{c}_i$ and the local pose~$\hat{\mathbf{K}}^{\mathrm{L}}$, respectively.
The local branch scores patch--joint pairs directly; the global branch first modulates their features using context~$\mathbf{g}_{\mathrm{v}}$.
Pair compatibility and reliability produce scores normalized into local/global probabilities, which gate~$\alpha$ fuses into weights~$\pi_{i,n_{\mathrm{j}}}$.
Weighted voting and clustering of pelvis candidates~$\mathbf{r}_{i,n_{\mathrm{j}}}$ estimate $\hat{\mathbf{K}}^{\mathrm{G}}_{\mathrm{root}}$.
}
\label{fig:jvc_pipeline}
\end{figure*}

%% file: fig/sota_qual_comparison.tex
\begin{figure*}[t]
\begin{center}
\includegraphics[width=1.0\linewidth]{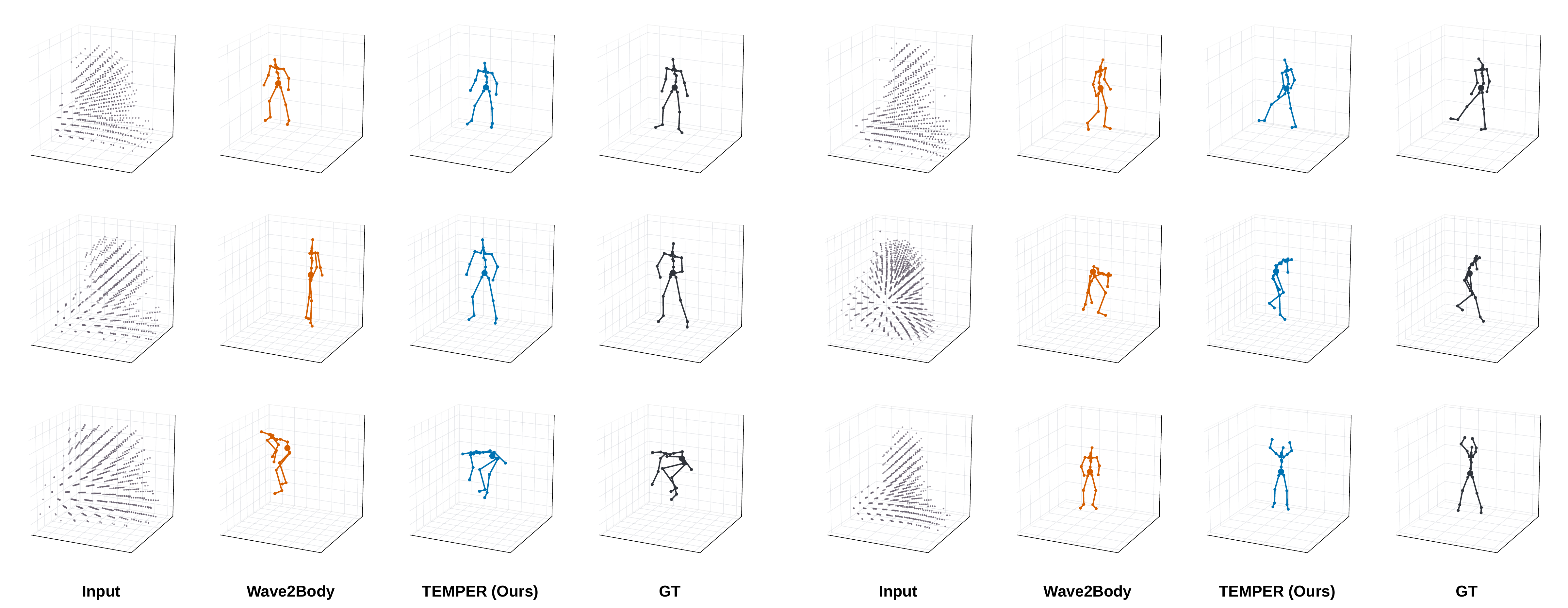}
\end{center}
\vspace{-4mm}
\caption{
\textbf{Qualitative comparison of 3D human pose estimation with Wave2Body~\cite{liang2026wave2body} on the M4Human~\cite{fan2026m4human} cross-subject split.}}
\label{fig:sota_qual_comparison}
\end{figure*}

%% file: tab/abl_distance_token.tex
\begin{table}[t]
\centering
\footnotesize
\setlength{\tabcolsep}{4pt}
\caption{\textbf{Ablation of human distance token on M4Human~\cite{fan2026m4human}.}}
\vspace{-2mm}
\begin{tabular}{@{}cccc@{}}
\toprule
Tokenization & Distance & Absolute MPJPE~$\downarrow$ & Root error~$\downarrow$ \\ 
\midrule
Nearest~\cite{liang2026wave2body} & None & 91.98  & 68.03 \\
Nearest~\cite{liang2026wave2body} & Human & 90.64 & 66.91 \\
Adaptive radius & None & 91.47 & 67.41 \\
Adaptive radius & Human & \textbf{89.39} & \textbf{65.96} \\

\bottomrule
\end{tabular}
\label{tab:abl_distance_token}
\end{table}

%% file: tab/abl_temporal.tex
\begin{table}[t]
\centering
\footnotesize
\setlength{\tabcolsep}{2.5pt}
\caption{\textbf{Ablation of motion vector guided attention~(MVGA) on M4Human~\cite{fan2026m4human}.}}
\vspace{-2mm}
\begin{tabular}{@{}ccccc@{}}
\toprule
MGFA & Motion vector & Temporal bias & Absolute MPJPE~$\downarrow$ & Root error~$\downarrow$ \\ 
\midrule
\ding{55} & \ding{55} & \ding{55} & 94.94 & 68.75 \\
\ding{51} & \ding{55} & \ding{55} & 90.83 & 67.91 \\
\ding{51} & \ding{51} & \ding{55} & 90.08 & 67.11 \\
\ding{51} & \ding{51} & \ding{51} & \textbf{89.39} & \textbf{65.96} \\
\bottomrule
\end{tabular}
\label{tab:abl_temporal}
\end{table}

%% file: tab/abl_root.tex
\begin{table}[t]
\centering
\footnotesize
\setlength{\tabcolsep}{4pt}
\caption{\textbf{Ablation of joint vote clustering on M4Human~\cite{fan2026m4human}.}}
\vspace{-2mm}
\begin{tabular}{@{}ccccc@{}}
\toprule
Joint & Voting & Global branch & Absolute MPJPE~$\downarrow$ & Root error~$\downarrow$ \\ 
\midrule
\ding{55} & \ding{55} & \ding{55} & 92.24 & 69.88 \\
\ding{51} & \ding{55}  & \ding{55} & 91.45 & 69.38 \\
\ding{51} & \ding{51}  & \ding{55} & 90.59 & 67.60 \\
\ding{51} & \ding{51}  & \ding{51} & \textbf{89.39} & \textbf{65.96} \\
\bottomrule
\end{tabular}
\label{tab:abl_root}
\end{table}

%% file: sec/4_implementation_details.tex
\section{Implementation details}
\label{sec:implementation_details}

We implement TEMPER in PyTorch.
We use AdamW with a fixed learning rate of $6 \times 10^{-4}$ and a mini-batch size of 1,024 for radar tokenizer pretraining.
For joint training and final refinement, we use initial learning rates of $5 \times 10^{-5}$ and $1 \times 10^{-4}$, respectively, both with a mini-batch size of 128 and cosine annealing.
Weight decay is $10^{-4}$ for radar pretraining and $10^{-2}$ for the subsequent stages.
For pose estimation on M4Human, we use four radar frames, each sampled or padded to 1,024 points without root-centered cropping.
The radar tokenizer is pretrained with a masking ratio of 0.6, while the body tokenizer is initialized from the pretrained Wave2Body checkpoint.
Both tokenizers remain frozen during joint training, and only the refinement module is optimized during final refinement.
We set $\lambda_{\mathrm{a}}=\lambda_{\mathrm{h}}=0.1$ for radar pretraining and $(\lambda_{\mathrm{z}},\lambda_{\mathrm{b}},\lambda_{\mathrm{r}})=(0.3,1.0,0.5)$ for joint training.
We train the radar tokenizer for 80 epochs, followed by 25 epochs each for joint training and final refinement, on NVIDIA GeForce RTX 4090 GPUs.

%% file: sec/5_experiments.tex
\section{Experiments}
\label{sec:experiments}

\input{tab/abl_refine}

\input{tab/sota_temporal}

\input{tab/sota_hpe}

\input{tab/sota_hpe_comp}

\subsection{Datasets}
We evaluate TEMPER on M4Human~\cite{fan2026m4human} and mmBody~\cite{chen2022mmbody}.
M4Human contains approximately 661K frames from 20 subjects performing 50 actions.
We use its cross-subject and cross-action splits and report results for In-Place, Sit-In-Place, and Non-In-Place actions, together with the sample-weighted micro-average.
mmBody contains over 200K frames of 100 motions performed by 20 subjects under diverse environmental conditions.

\subsection{Evaluation metrics}
We report absolute mean per-joint position error~(MPJPE), the mean Euclidean joint error in radar coordinates without alignment, and root error, the Euclidean pelvis error.
Root-aligned MPJPE centers each pose at its own pelvis; Procrustes-aligned MPJPE~(PA-MPJPE) applies optimal scale, rotation, and translation alignment.
All errors are in millimeters; lower is better.

\subsection{Ablation study}
We ablate human distance tokens, MVGA, JVC, and local--global refinement on the M4Human~\cite{fan2026m4human} cross-subject split.

\noindent\textbf{Effectiveness of human distance tokens and adaptive patch grouping.}
Table~\ref{tab:abl_distance_token} evaluates human distance tokens and adaptive patch grouping.
Human distance tokens improve both metrics under either grouping strategy, reducing absolute MPJPE by 2.08~mm and root error by 1.45~mm with adaptive grouping.
Adaptive grouping further improves performance over nearest-neighbor grouping.

\noindent\textbf{Effectiveness of motion vector guided attention.}
Table~\ref{tab:abl_temporal} evaluates MGFA, motion vectors, and temporal bias.
MGFA reduces absolute MPJPE by 4.11~mm, while motion vectors and temporal bias further improve performance.

\noindent\textbf{Effectiveness of joint vote clustering.}
Table~\ref{tab:abl_root} evaluates JVC components.
Incorporating joint information, voting, and global context progressively improves both metrics.
The full JVC reduces root error by 3.92~mm and absolute MPJPE by 2.85~mm, improving pelvis localization.

\noindent\textbf{Effectiveness of local--global refinement.}
Table~\ref{tab:abl_refine} shows that local--global refinement reduces absolute MPJPE by 1.30~mm and root error by 1.05~mm by combining local body features with global localization information.

\subsection{Comparison with state-of-the-art methods}

\noindent\textbf{Quantitative results.}
Table~\ref{tab:sota_hpe} compares TEMPER with state-of-the-art methods on M4Human and mmBody.
Compared with Wave2Body~\cite{liang2026wave2body}, TEMPER reduces micro-average absolute MPJPE by 12.82\% and 20.05\% on M4Human cross-subject and cross-action splits, respectively, and by 7.98\% on mmBody.
These results show consistent improvements in global 3D human pose estimation.
Table~\ref{tab:m4human_absolute_main} compares TEMPER with Wave2Body across four metrics.
TEMPER improves root error, root-aligned MPJPE, and PA-MPJPE, with particularly large gains on Non-In-Place actions, demonstrating better pelvis localization and relative pose estimation.

\noindent\textbf{Comparison of temporal modeling methods.}
Table~\ref{tab:sota_temporal} compares MVGA with existing temporal methods adapted to radar patch features on M4Human~\cite{fan2026m4human}.
Our method achieves the lowest absolute MPJPE and root error, outperforming the strongest baseline, MSTPFormer~\cite{peng2026mstpformer}, by 0.65~mm and 0.64~mm, respectively.

\noindent\textbf{Qualitative results.}
Figure~\ref{fig:sota_qual_comparison} compares TEMPER with Wave2Body on M4Human.
TEMPER estimates pelvis locations more accurately despite sparse radar observations and better recovers body orientation, bent postures, and raised arms.
These results show improvements in both human localization and relative pose estimation.

%% file: tab/abl_refine.tex
\begin{table}[t]
\centering
\footnotesize
\setlength{\tabcolsep}{4pt}
\caption{\textbf{Ablation of local--global refinement on M4Human~\cite{fan2026m4human}.}}
\vspace{-2mm}
\begin{tabular}{@{}ccc@{}}
\toprule
Method & Absolute MPJPE~$\downarrow$ & Root error~$\downarrow$ \\ 
\midrule
w/o refine & 90.69 & 67.01 \\
w/ refine~(Ours) & \textbf{89.39} & \textbf{65.96} \\
\bottomrule
\end{tabular}
\label{tab:abl_refine}
\end{table}

%% file: tab/sota_temporal.tex
\begin{table}[t]
\centering
\footnotesize
\setlength{\tabcolsep}{4pt}
\caption{\textbf{Quantitative comparison of various temporal techniques on M4Human~\cite{fan2026m4human}.}}
\vspace{-2mm}
\begin{tabular}{@{}lcc@{}}
\toprule
Methods & Absolute MPJPE~$\downarrow$ & Root error~$\downarrow$ \\ 
\midrule
Transformer~\cite{vaswani2017attention} & 91.85 & 68.93 \\
PoseFormerV2~\cite{zhao2023poseformerv2} & 91.73 & 68.30 \\
DSTFormer~\cite{zhang2024dstformer} & 91.55 & 66.91 \\
PS-Mamba~\cite{dong2025ps} & 90.64 & 67.04 \\
MSTPFormer~\cite{peng2026mstpformer} & 90.04 & 66.60 \\
MVGA (Ours) & \textbf{89.39} & \textbf{65.96} \\
\bottomrule
\end{tabular}
\label{tab:sota_temporal}
\end{table}

%% file: tab/sota_hpe.tex
\begin{table*}[t]
\centering
\footnotesize
\setlength{\tabcolsep}{4pt}
\caption{\textbf{Quantitative comparison with SOTA methods of
3D human pose estimation.} All values are in absolute MPJPE on M4Human~\cite{fan2026m4human} and mmBody~\cite{chen2022mmbody} datasets.}
\vspace{-2mm}
\begin{tabular}{@{}llcccccc@{}}
\toprule
Dataset / Split & Action Group & TEMPER~(Ours) & Wave2Body~\cite{liang2026wave2body} & WiCompass~\cite{liang2026wicompass} & RT-Mesh~\cite{fan2026m4human} & mmMesh~\cite{xue2021mmmesh} & mmDiff~\cite{fan2024diffusion} \\
\midrule
M4Human~\cite{fan2026m4human} / Cross-Subject & In-Place & \textbf{81.79} & 90.62 & 100.83 & 109.60 & 128.96 & 131.58 \\
& Sit-In-Place & \textbf{86.93} & 99.30 & 117.44 & 130.80 & 162.65 & 158.11 \\
& Non-In-Place & \textbf{105.54} & 127.62 & 137.91 & 151.80 & 175.33 & 182.60 \\
& Micro Average & \textbf{89.39} & 102.53 & 113.53 & 120.20 &  146.10 & 149.42 \\
\midrule
M4Human~\cite{fan2026m4human} / Cross-Action & In-Place & \textbf{79.46} & 97.30 & 93.92 & 107.20 & 129.32 & 138.71 \\
& Sit-In-Place & \textbf{95.13} & 118.29 & 125.77 & 120.00 & 122.51 & 151.82 \\
& Non-In-Place & \textbf{107.49} & 137.26 & 151.16 & 152.60 & 183.84 & 193.12 \\
& Micro Average & \textbf{92.15} & 115.26 & 119.81 & 122.00 & 150.34 & 161.64 \\
\midrule
mmBody~\cite{chen2022mmbody} & All & \textbf{117.94} & 128.17 & 139.69 & - & 145.79 & 267.37 \\
\bottomrule
\end{tabular}
\label{tab:sota_hpe}
\end{table*}

%% file: tab/sota_hpe_comp.tex
\begin{table*}[t]
\centering
\caption{\textbf{Quantitative comparison with a SOTA method across additional evaluation metrics.} All values are in mm; lower is better.}
\vspace{-2mm}
\label{tab:m4human_absolute_main}
\setlength{\tabcolsep}{1.8pt}
\scriptsize
\begin{tabular*}{\textwidth}{@{\extracolsep{\fill}}llcccccccc@{}}
\toprule
& & \multicolumn{2}{c}{Absolute MPJPE \(\downarrow\)} & \multicolumn{2}{c}{Root error \(\downarrow\)} & \multicolumn{2}{c}{Root-aligned MPJPE \(\downarrow\)} & \multicolumn{2}{c}{PA-MPJPE \(\downarrow\)} \\
\cmidrule(lr){3-4}\cmidrule(lr){5-6}\cmidrule(lr){7-8}\cmidrule(lr){9-10}
Split & Action Group & TEMPER & Wave2Body~\cite{liang2026wave2body} & TEMPER & Wave2Body~\cite{liang2026wave2body} & TEMPER & Wave2Body~\cite{liang2026wave2body} & TEMPER & Wave2Body~\cite{liang2026wave2body} \\
\midrule
Cross-Subject & In-Place & \textbf{81.79} & 90.62 & \textbf{60.89} & 67.76 & \textbf{62.42} & 66.80 & \textbf{46.84} & 50.83 \\
 & Sit-In-Place & \textbf{86.93} & 99.30 & \textbf{72.74} & 85.16 & \textbf{61.63} & 64.14  & \textbf{46.62} & 48.69 \\
 & Non-In-Place & \textbf{105.54} & 127.62 & \textbf{74.02} & 88.20 & \textbf{82.03} & 95.40 & \textbf{60.68} & 68.36 \\
\midrule
Cross-Action & In-Place & \textbf{79.46} &  97.30 & \textbf{50.64} & 62.23  & \textbf{64.32} & 75.64 & \textbf{56.81} & 67.64 \\
 & Sit-In-Place & \textbf{95.13} & 118.29 & \textbf{63.15} & 84.41 & \textbf{77.48} & 89.93  & \textbf{68.43} & 73.09 \\
 & Non-In-Place & \textbf{107.49} & 137.26 & \textbf{68.80} & 91.10 & \textbf{84.85} & 100.84 & \textbf{68.78} & 78.68 \\
\bottomrule
\end{tabular*}
\end{table*}

%% file: sec/6_conclusion.tex
\section{Conclusion}
\label{sec:conclusion}
We propose TEMPER, a framework for global 3D human pose estimation from sparse and noisy radar point clouds.
To improve human localization, we introduce a human distance token that encodes body proximity and joint vote clustering that estimates the pelvis position from radar observations and the predicted local pose.
To complement incomplete per-frame observations, motion vector guided attention integrates information across frames while accounting for human motion.
Local--global refinement further corrects joint coordinates using localization and body information.
Experiments on M4Human and mmBody show that TEMPER outperforms previous methods in global 3D human pose estimation.

%% file: sec/X_suppl.tex
\clearpage
\maketitlesupplementary

\appendix

\setcounter{section}{0}
\setcounter{table}{0}
\setcounter{figure}{0}

\renewcommand{\thesection}{S\arabic{section}}
\renewcommand{\thetable}{S\arabic{table}}   
\renewcommand{\thefigure}{S\arabic{figure}}

\renewcommand{\theHsection}{S\arabic{section}}
\renewcommand{\theHtable}{S\arabic{table}}
\renewcommand{\theHfigure}{S\arabic{figure}}

In this supplementary material, we present additional experiments, discussions and other results that could not be included in the main manuscript due to the lack of pages.
The contents are summarized below:
\begin{itemize}
\item \ref{sec:supp_model_config}. Details of model configurations and reconstruction
\item \ref{sec:supp_tokenization}. Analysis on human distance token
\item \ref{sec:supp_motion_vec}. Visualization of motion vector
\item \ref{sec:quantitative_statistics}. Quantitative results with standard deviations
\item \ref{sec:supp_add_ablation}. Effectiveness of TEMPER components
\item \ref{sec:supp_more_qual}. More qualitative results
\item \ref{sec:supp_limit_and_societal}. Limitations and societal 
impacts
\end{itemize}

\section{Details of model configurations and reconstruction}
\label{sec:supp_model_config}

We provide additional model configurations and reconstruction details for TEMPER.
Unless otherwise specified, all other configurations follow Wave2Body~\cite{liang2026wave2body}.

\noindent\textbf{Radar tokenization and pretraining.}
For radar representation pretraining, we aggregate observations from four frames and sample 1,024 points to construct a single point cloud.
Both the point geometry and human distance encoders use the same 96 patch centers selected by farthest-point sampling, with at most 32 points per patch.
The two encoders produce 128- and 64-dimensional features, respectively, and each employs two Transformer layers with four attention heads.
During pretraining, 60\% of valid patches are randomly masked in each branch, with independent masking patterns.

For adaptive tokenization, the radius of each human distance patch is determined by:
\begin{equation}
\rho_{t,i}=\operatorname{clip}\left(
1.5d_{t,i}^{(8)},\,0.08,\,0.35
\right),
\label{eq:supp_adaptive_radius}
\end{equation}
where $d_{t,i}^{(8)}$ denotes the distance from the $i$-th patch center in frame $t$ to its eighth nearest point, including the center itself.
The operator $\operatorname{clip}(x,a,b)=\min(\max(x,a),b)$ restricts $x$ to the interval $[a,b]$.
Thus, the radius is 1.5 times the distance from the eighth closest point, bounded between 0.08 and 0.35~m.
Each patch retains up to 32 nearest points within the radius, excluding points outside it.
Both encoders use the same patch centers, allowing their features to be concatenated.

\noindent\textbf{Reconstruction details.}
The geometry decoder reconstructs center-relative coordinates and radar intensity, while the human distance decoder reconstructs coordinates and sigmoid-based human proximity scores.
For each radar point $\mathbf{p}_{t,n}$, the human proximity target is defined as:
\begin{equation}
s_{t,n}^{\mathrm{h}}=
\exp\left(
-\frac{d_{\mathrm{h}}(\mathbf{p}_{t,n},\mathcal{M}_t)}
{\sigma_{\mathrm{h}}}
\right),
\label{eq:supp_human_target}
\end{equation}
where $\mathcal{M}_t$ is the corresponding source-frame body mesh, $d_{\mathrm{h}}$ is the shortest distance to its surface (zero for points inside the body), and $\sigma_{\mathrm{h}}=0.1$~m controls the decay.
Thus, points near or inside the body receive higher target scores.

Coordinate reconstruction uses bidirectional nearest neighbor Euclidean distances, while intensity reconstruction uses mean squared error~(MSE).
Human proximity reconstruction also uses MSE, but the predicted and ground truth scores are first matched through bidirectional nearest neighbor correspondences based on their reconstructed coordinates.
Invalid points and unavailable human distance labels are excluded from the corresponding losses.
During pose estimation, the reconstruction decoders are discarded, and only the pretrained encoders are used.

\noindent\textbf{MVGA configuration.}
During pose estimation, four radar frames are processed separately, producing 96 tokens per frame and 384 tokens in total.
The concatenated 192-dimensional radar features are projected to 256 dimensions and processed by two MVGA blocks, each using eight attention heads.
For each query patch, MVGA selects up to 24 nearest valid patches from the entire temporal window according to the predicted motion guided distances, rather than selecting 24 patches independently from each frame.
We set the maximum motion displacement to $m_{\max}=0.5$~m per frame step for each coordinate component, the distance bias parameter to $\beta_{\mathrm{d}}=0.25$, and the temporal bias weight to $\lambda_{\mathrm{t}}=0.1$.

\noindent\textbf{Body token configuration.}
The pretrained body tokenizer represents a 22-joint local pose using 24 body tokens of dimension 256, distributed across five anatomical regions with 5, 5, 4, 5, and 5 tokens, respectively.
Each region has a separate codebook containing 96 entries.
The radar-to-body translator uses four cross-attention blocks followed by two self-attention blocks to predict continuous body embeddings.
These embeddings are quantized using the corresponding region-specific codebooks and decoded into a local pose.
Predictions for joints shared across multiple regions are averaged, and the pelvis coordinate is set to zero to maintain a root-relative representation.

\noindent\textbf{JVC voting and clustering.}
JVC uses 256-dimensional motion-aligned features and their original patch centers to generate pelvis candidates from valid patch--joint pairs.
With 384 patch tokens and 22 joints, up to 8,448 candidates are generated per sample.
Local and global pair scores are independently normalized over all valid patch--joint pairs, and their probability distributions are combined using a sample-wise learned fusion gate.

To aggregate these candidates, let $\mathcal{I}$ denote the set of valid patch indices and $J$ the number of joints.
Each pair $(i,j)$, where $i\in\mathcal{I}$ and $j\in\{1,\ldots,J\}$, generates a pelvis candidate $\mathbf{r}_{i,j}=\mathbf{c}_i-\hat{\mathbf{k}}^{\mathrm{L}}_j$, where $\mathbf{c}_i\in\mathbb{R}^{3}$ is the observed patch center and $\hat{\mathbf{k}}^{\mathrm{L}}_j\in\mathbb{R}^{3}$ is the predicted pelvis-relative coordinate of joint $j$.
Let $\pi_{i,j}$ denote the fused probability assigned to this candidate, normalized such that $\sum_{i\in\mathcal{I}}\sum_{j=1}^{J}\pi_{i,j}=1$.

The initial pelvis estimate is obtained by the probability-weighted mean:
\begin{equation}
\mathbf{r}^{(0)}=
\sum_{i\in\mathcal{I}}\sum_{j=1}^{J}
\pi_{i,j}\mathbf{r}_{i,j}.
\label{eq:supp_vote_initial}
\end{equation}
We then perform two Gaussian-based reweighting updates:
\begin{equation}
\begin{aligned}
w_{i,j}^{(k)}
&=
\frac{
\pi_{i,j}
\exp\left(
-\frac{\|\mathbf{r}_{i,j}-\mathbf{r}^{(k-1)}\|_2^2}
{2h_{\mathrm{c}}^2}
\right)
}{
\sum\limits_{u\in\mathcal{I}}\sum\limits_{v=1}^{J}
\pi_{u,v}
\exp\left(
-\frac{\|\mathbf{r}_{u,v}-\mathbf{r}^{(k-1)}\|_2^2}
{2h_{\mathrm{c}}^2}
\right)
},\\
\mathbf{r}^{(k)}
&=
\sum_{i\in\mathcal{I}}\sum_{j=1}^{J}
w_{i,j}^{(k)}\mathbf{r}_{i,j},
\quad k=1,2.
\end{aligned}
\label{eq:supp_vote_clustering}
\end{equation}
Here, $\mathbf{r}^{(k)}\in\mathbb{R}^{3}$ denotes the pelvis estimate after the $k$-th update, and $w_{i,j}^{(k)}$ is the normalized weight assigned to candidate $\mathbf{r}_{i,j}$ at that update.
The squared Euclidean distance $\|\mathbf{r}_{i,j}-\mathbf{r}^{(k-1)}\|_2^2$ measures the spatial discrepancy between the candidate and the preceding pelvis estimate.
The Gaussian term assigns larger weights to candidates closer to the preceding estimate, with bandwidth $h_{\mathrm{c}}=0.35$~m controlling the influence of spatial distance.
Multiplication by $\pi_{i,j}$ preserves the learned voting probabilities, while the denominator normalizes the weights to sum to one over all valid candidates.

The updated pelvis position $\mathbf{r}^{(k)}$ is computed as the weighted average of candidate coordinates using these normalized weights.
At each update, the original fused probabilities $\pi_{i,j}$ are reused rather than the weights from the preceding iteration.
Consequently, clustering consists of one initial weighted mean and two reweighting updates, yielding $\mathbf{r}^{(2)}$.
Finally, a residual MLP predicts an additional pelvis correction from pooled patch features, pooled joint features, and $\mathbf{r}^{(2)}$ to obtain the final JVC pelvis estimate.

\noindent\textbf{Final pose refinement.}
The local--global refiner uses 128-dimensional features and four-head cross-attention between joint queries and quantized body tokens.
Its final coordinate correction layer is initialized with zero weights and biases, so the initial refined prediction equals the preceding global pose estimate.
The refiner predicts coordinate corrections for all 22 joints, including the pelvis, without modifying or re-decoding the body tokens.

\section{Analysis on human distance token}
\label{sec:supp_tokenization}

Figure~\ref{fig:supp_patch_visualization} compares K-nearest neighbor~(KNN) grouping by Wave2Body~\cite{liang2026wave2body} with adaptive patch grouping for human distance tokenization.
The KNN grouping selects a fixed number of points, which can produce spatially dispersed patches when nearby observations are limited.
In the first two rows, some patches span distant regions and combine points near the human body with points far from it.
Adaptive grouping instead keeps the selected points within a compact neighborhood around the same patch center, reducing the mixing of spatially separated observations.
The last two rows illustrate another limitation of KNN grouping: patches centered near individual joints can cover a broad region extending beyond the corresponding body part.
Our adaptive grouping produces more localized patches around these centers, better preserving the spatial specificity of human distance information.
These examples illustrate how adaptive grouping avoids overly broad neighborhoods when constructing human distance tokens.
Furthermore, Table~\ref{tab:distance_reconstruction} shows that the predicted human distances achieve a Pearson correlation of 0.776 with the ground truth on M4Human~\cite{fan2026m4human}, demonstrating that the human distance tokens capture meaningful distance information.

\section{Visualization of motion vector}
\label{sec:supp_motion_vec}

\begin{figure*}[t]
    \centering
    \includegraphics[width=\textwidth]{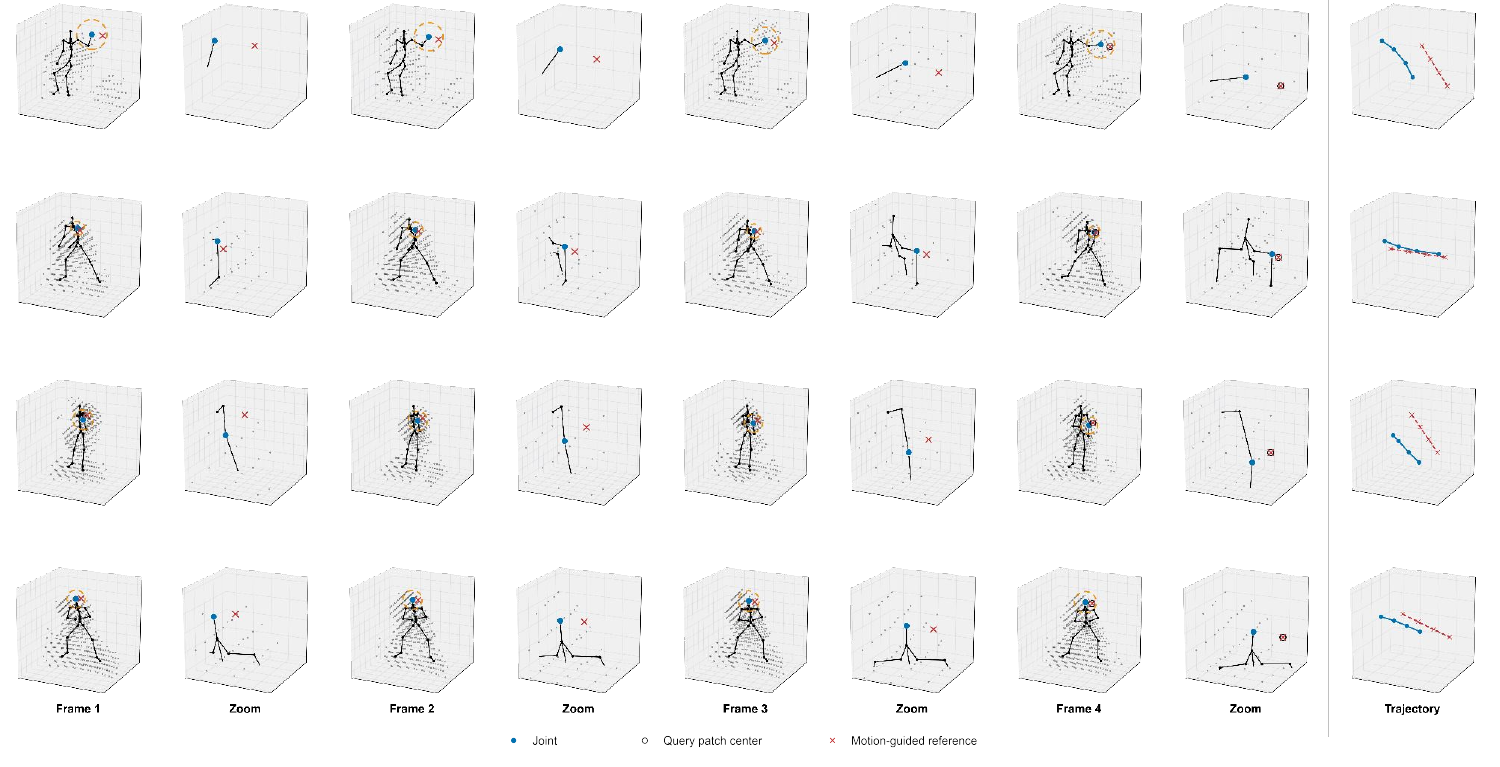}
    \caption{\textbf{Visualization of predicted patch motion alongside ground truth joint motion.}
    Each row presents an example across four frames with enlarged views.
    Blue markers indicate the ground truth joint, hollow circle marks the query patch centers, and red crosses indicate motion-guided reference positions.
    The final column compares the trajectories of the motion guided reference positions and the corresponding ground truth joint.
    The examples illustrate similar motion patterns between the predicted reference positions and nearby joints.}
    \label{fig:supp_motion_vec}
\end{figure*}

Figure~\ref{fig:supp_motion_vec} shows the motion guided reference positions of a query patch center across four frames. 
The enlarged views show each reference position alongside the nearby ground truth joint.

Each example shows a patch near a moving joint, together with its motion guided reference positions.
The final column compares the predicted patch displacement with that of the nearby ground-truth joint. In these examples, the patch and joint generally move in similar directions, suggesting that the predicted motion vectors capture local body movement.

\input{tab/supp_distance}

\section{Quantitative results with standard deviations}
\label{sec:quantitative_statistics}

\input{tab/supp_sota_hpe_mean_std.tex}
\input{tab/supp_sota_hpe_comp_mean_std.tex}

We report the mean and sample standard deviation over five random seeds for all TEMPER results in these two tables.
All baseline results are taken from Wave2Body~\cite{liang2026wave2body}.
Table~\ref{tab:supp_sota_hpe} shows that TEMPER achieves the lowest mean absolute MPJPE across all reported settings on M4Human and mmBody, with improvements exceeding the observed variation across seeds.
Table~\ref{tab:supp_main} further shows consistent gains over Wave2Body in root error, root-aligned MPJPE, and PA-MPJPE.
The small standard deviations relative to these gains support the consistency of our improvements in both pelvis localization and pose estimation.

\section{Effectiveness of TEMPER components}
\label{sec:supp_add_ablation}

\input{tab/supp_each_block}

Table~\ref{tab:supp_abl_block} evaluates the cumulative contributions of our components on the cross-subject split of M4Human dataset.
Progressively incorporating human distance tokens, MVGA, JVC, and final refinement consistently reduces both absolute MPJPE and root error.
Human distance tokenization improves pose estimation, and adding MVGA further reduces absolute MPJPE by 4.97~mm.
JVC provides additional improvements in pelvis localization, reducing root error by 4.19~mm.
Final refinement further improves both metrics, yielding absolute MPJPE of 89.39~mm and root error of 65.96~mm.
These consistent gains support the complementary contributions of the proposed components to absolute pose estimation.

\section{More qualitative results}
\label{sec:supp_more_qual}

Figures~\ref{fig:supp_qual_s3} and~\ref{fig:supp_qual_mmbody} provide additional comparisons with Wave2Body on the M4Human cross-action split and mmBody, respectively.
On M4Human, TEMPER predicts body locations and joint configurations closer to the ground truth.
For example, the second and third rows of Figure~\ref{fig:supp_qual_s3} show reduced displacement of the predicted skeleton.
TEMPER better recovers the extended arms in the fourth row and the leg configuration in the fifth row.
The sixth row further shows that TEMPER correctly captures the raised arm, whereas Wave2Body predicts a different arm configuration.

On mmBody, the examples show clear differences in upper body pose estimation.
In the second row of Figure~\ref{fig:supp_qual_mmbody}, TEMPER avoids the incorrectly raised arm predicted by Wave2Body.
In the third row, TEMPER more accurately recovers the pose with both arms extended.
In the fourth row, Wave2Body incorrectly raises both arms, while TEMPER places them closer to the ground truth.
These examples illustrate more accurate recovery of body position and pose across the two datasets.

\input{fig/supp_limitation}

\section{Limitations and societal 
impacts}
\label{sec:supp_limit_and_societal}

\noindent\textbf{Limitations.}
Our TEMPER achieves strong performance in global 3D human pose estimation by effectively leveraging human-aware representations and temporal information.
Nevertheless, several limitations remain beyond the scope of our current framework, with representative failure cases shown in Figure~\ref{fig:limitation}.
First, our framework is primarily trained and evaluated on common human activities, and its generalization to extreme or highly unusual body poses remains unexplored.
For instance, complex acrobatic movements or highly contorted poses may differ substantially from the body configurations observed during training.
Second, extreme motions involving rapid and abrupt changes in body movement may introduce additional challenges beyond the motion patterns represented in the training datasets.
Third, generalization to individuals with substantially different body proportions, such as toddlers or people with extreme body shapes, remains unexplored.
Introducing radar-based 3D human pose estimation datasets that encompass extreme poses, extreme motions, and diverse body shapes could further advance the field by enabling more robust and generalizable pose estimation.

\noindent\textbf{Societal impacts.}
Our method has potential applications in healthcare, human activity monitoring, autonomous driving, and human-robot interaction.
Unlike RGB-based approaches, mmWave radar enables human motion understanding without capturing identifiable visual appearances, offering advantages for privacy-sensitive applications.
However, due to the inherent ambiguity and limited spatial resolution of radar observations, inaccurate pose predictions may occur in challenging real world scenarios.
Such errors could have serious consequences in safety-critical applications, particularly autonomous driving.
Therefore, deploying radar-based 3D human pose estimation in safety-critical systems requires thorough evaluation and validation under diverse real world conditions to ensure reliability and safety.

\clearpage

\input{fig/supp_patch_grouping}

\clearpage

\input{fig/supp_sota_hpe_qual_m4human}

\clearpage

\input{fig/supp_sota_hpe_qual_mmbody}

%% file: tab/supp_distance.tex
\begin{table}[t]
\centering
\footnotesize
\setlength{\tabcolsep}{6pt}
\caption{\textbf{Correlation analysis of human distance on M4Human~\cite{fan2026m4human}.}
We report the Pearson correlation between the ground-truth and predicted human distances.}
\vspace{-2mm}
\begin{tabular}{@{}lc@{}}
\toprule
Model & Distance correlation (Pearson $r$)~$\uparrow$ \\
\midrule
Human distance token & 0.776 \\
\bottomrule
\end{tabular}
\label{tab:distance_reconstruction}
\end{table}

%% file: tab/supp_sota_hpe_mean_std.tex
\begin{table*}[t]
\centering
\footnotesize
\setlength{\tabcolsep}{4pt}
\caption{\textbf{Quantitative comparison with SOTA methods of 3D human pose estimation.} All values are absolute MPJPE in mm on M4Human~\cite{fan2026m4human} and mmBody~\cite{chen2022mmbody}. TEMPER reports mean $\pm$ sample standard deviation over five seeds.}
\vspace{-2mm}
\resizebox{\textwidth}{!}{
\begin{tabular}{@{}llcccccc@{}}
\toprule
Dataset / Split & Action Group & TEMPER~(Ours) & Wave2Body~\cite{liang2026wave2body} & WiCompass~\cite{liang2026wicompass} & RT-Mesh~\cite{fan2026m4human} & mmMesh~\cite{xue2021mmmesh} & mmDiff~\cite{fan2024diffusion} \\
\midrule
M4Human~\cite{fan2026m4human} / Cross-Subject & In-Place & \(\mathbf{81.79 \pm 0.13}\) & \(90.62 \pm 0.74\) & \(100.83 \pm 0.73\) & 109.60 & \(128.96 \pm 2.71\) & \(131.58 \pm 5.33\) \\
 & Sit-In-Place & \(\mathbf{86.93 \pm 1.40}\) & \(99.30 \pm 2.54\) & \(117.44 \pm 2.53\) & 130.80 & \(162.65 \pm 2.67\) & \(158.11 \pm 13.50\) \\
 & Non-In-Place & \(\mathbf{105.54 \pm 0.46}\) & \(127.62 \pm 0.64\) & \(137.91 \pm 4.20\) & 151.80 & \(175.33 \pm 2.57\) & \(182.60 \pm 8.13\) \\
 & Micro Average & \(\mathbf{89.39 \pm 0.11}\) & \(102.53 \pm 0.29\) & \(113.53 \pm 1.91\) & 120.20 & \(146.10 \pm 2.46\) & \(149.42 \pm 5.32\) \\
\midrule
M4Human~\cite{fan2026m4human} / Cross-Action & In-Place & \(\mathbf{79.46 \pm 0.30}\) & \(97.30 \pm 0.66\) & \(93.92 \pm 2.18\) & 107.20 & \(129.32 \pm 1.09\) & \(138.71 \pm 3.70\) \\
 & Sit-In-Place & \(\mathbf{95.13 \pm 1.62}\) & \(118.29 \pm 4.30\) & \(125.77 \pm 1.69\) & 120.00 & \(122.51 \pm 1.68\) & \(151.82 \pm 15.10\) \\
 & Non-In-Place & \(\mathbf{107.49 \pm 0.13}\) & \(137.26 \pm 0.75\) & \(151.16 \pm 8.71\) & 152.60 & \(183.84 \pm 1.64\) & \(193.12 \pm 3.19\) \\
 & Micro Average & \(\mathbf{92.15 \pm 0.27}\) & \(115.26 \pm 0.98\) & \(119.81 \pm 4.36\) & 122.00 & \(150.34 \pm 1.03\) & \(161.64 \pm 4.55\) \\
\midrule
mmBody~\cite{chen2022mmbody} & All & \(\mathbf{117.94 \pm 1.06}\) & \(128.17 \pm 1.87\) & \(139.69 \pm 4.43\) & - & \(145.79 \pm 2.91\) & \(267.37 \pm 19.36\) \\
\bottomrule
\end{tabular}
}
\label{tab:supp_sota_hpe}
\end{table*}

%% file: tab/supp_sota_hpe_comp_mean_std.tex
\begin{table*}[t]
\centering
\caption{\textbf{Quantitative comparison with the SOTA method across additional evaluation metrics.} All values are in mm; lower is better. TEMPER reports mean $\pm$ sample standard deviation over five seeds.}
\vspace{-2mm}
\label{tab:supp_main}
\setlength{\tabcolsep}{1.8pt}
\scriptsize
\resizebox{\textwidth}{!}{
\begin{tabular}{@{}llcccccccc@{}}
\toprule
& & \multicolumn{2}{c}{Absolute MPJPE \(\downarrow\)} & \multicolumn{2}{c}{Root error \(\downarrow\)} & \multicolumn{2}{c}{Root-aligned MPJPE \(\downarrow\)} & \multicolumn{2}{c}{PA-MPJPE \(\downarrow\)} \\
\cmidrule(lr){3-4}\cmidrule(lr){5-6}\cmidrule(lr){7-8}\cmidrule(lr){9-10}
Split & Action Group & TEMPER & Wave2Body~\cite{liang2026wave2body} & TEMPER & Wave2Body~\cite{liang2026wave2body} & TEMPER & Wave2Body~\cite{liang2026wave2body} & TEMPER & Wave2Body~\cite{liang2026wave2body} \\
\midrule
Cross-Subject & In-Place & \(\mathbf{81.79 \pm 0.13}\) & \(90.62 \pm 0.74\) & \(\mathbf{60.89 \pm 0.19}\) & \(67.76 \pm 0.80\) & \(\mathbf{62.42 \pm 0.27}\) & \(66.80 \pm 0.20\) & \(\mathbf{46.84 \pm 0.17}\) & \(50.83 \pm 0.07\) \\
 & Sit-In-Place & \(\mathbf{86.93 \pm 1.40}\) & \(99.30 \pm 2.54\) & \(\mathbf{72.74 \pm 2.02}\) & \(85.16 \pm 3.41\) & \(\mathbf{61.63 \pm 0.31}\) & \(64.14 \pm 0.20\) & \(\mathbf{46.62 \pm 0.17}\) & \(48.69 \pm 0.17\) \\
 & Non-In-Place & \(\mathbf{105.54 \pm 0.46}\) & \(127.62 \pm 0.64\) & \(\mathbf{74.02 \pm 0.43}\) & \(88.20 \pm 0.60\) & \(\mathbf{82.03 \pm 0.37}\) & \(95.40 \pm 0.31\) & \(\mathbf{60.68 \pm 0.21}\) & \(68.36 \pm 0.03\) \\
\midrule
Cross-Action & In-Place & \(\mathbf{79.46 \pm 0.30}\) & \(97.30 \pm 0.66\) & \(\mathbf{50.64 \pm 0.26}\) & \(62.23 \pm 0.48\) & \(\mathbf{64.32 \pm 0.32}\) & \(75.64 \pm 0.46\) & \(\mathbf{56.81 \pm 0.16}\) & \(67.64 \pm 0.46\) \\
 & Sit-In-Place & \(\mathbf{95.13 \pm 1.62}\) & \(118.29 \pm 4.30\) & \(\mathbf{63.15 \pm 2.72}\) & \(84.41 \pm 6.58\) & \(\mathbf{77.48 \pm 0.81}\) & \(89.93 \pm 2.75\) & \(\mathbf{68.43 \pm 0.54}\) & \(73.09 \pm 0.72\) \\
 & Non-In-Place & \(\mathbf{107.49 \pm 0.13}\) & \(137.26 \pm 0.75\) & \(\mathbf{68.80 \pm 0.23}\) & \(91.10 \pm 0.79\) & \(\mathbf{84.85 \pm 0.17}\) & \(100.84 \pm 0.41\) & \(\mathbf{68.78 \pm 0.16}\) & \(78.68 \pm 0.09\) \\
\bottomrule
\end{tabular}
}
\end{table*}

%% file: tab/supp_each_block.tex
\begin{table}[t]
\centering
\footnotesize
\setlength{\tabcolsep}{2pt}
\caption{\textbf{Effectiveness of each component of TEMPER on M4Human~\cite{fan2026m4human}.}}
\vspace{-2mm}
\begin{tabular}{@{}cccccc@{}}
\toprule
Human token & MVGA & JVC & Refiner &
Absolute MPJPE~$\downarrow$ & Root error~$\downarrow$ \\
\midrule
\ding{55} & \ding{55} & \ding{55} & \ding{55} & 102.53 & 75.56 \\
\ding{51} & \ding{55} & \ding{55} & \ding{55} & 98.58 & 75.06 \\
\ding{51} & \ding{51} & \ding{55} & \ding{55} & 93.61 & 71.20 \\
\ding{51} & \ding{51} & \ding{51} & \ding{55} & 90.69 & 67.01 \\
\ding{51} & \ding{51} & \ding{51} & \ding{51} & \textbf{89.39} & \textbf{65.96} \\
\bottomrule
\end{tabular}
\label{tab:supp_abl_block}
\end{table}

%% file: fig/supp_limitation.tex
\begin{figure}[htbp]
\begin{center}
\includegraphics[width=1.0\linewidth]{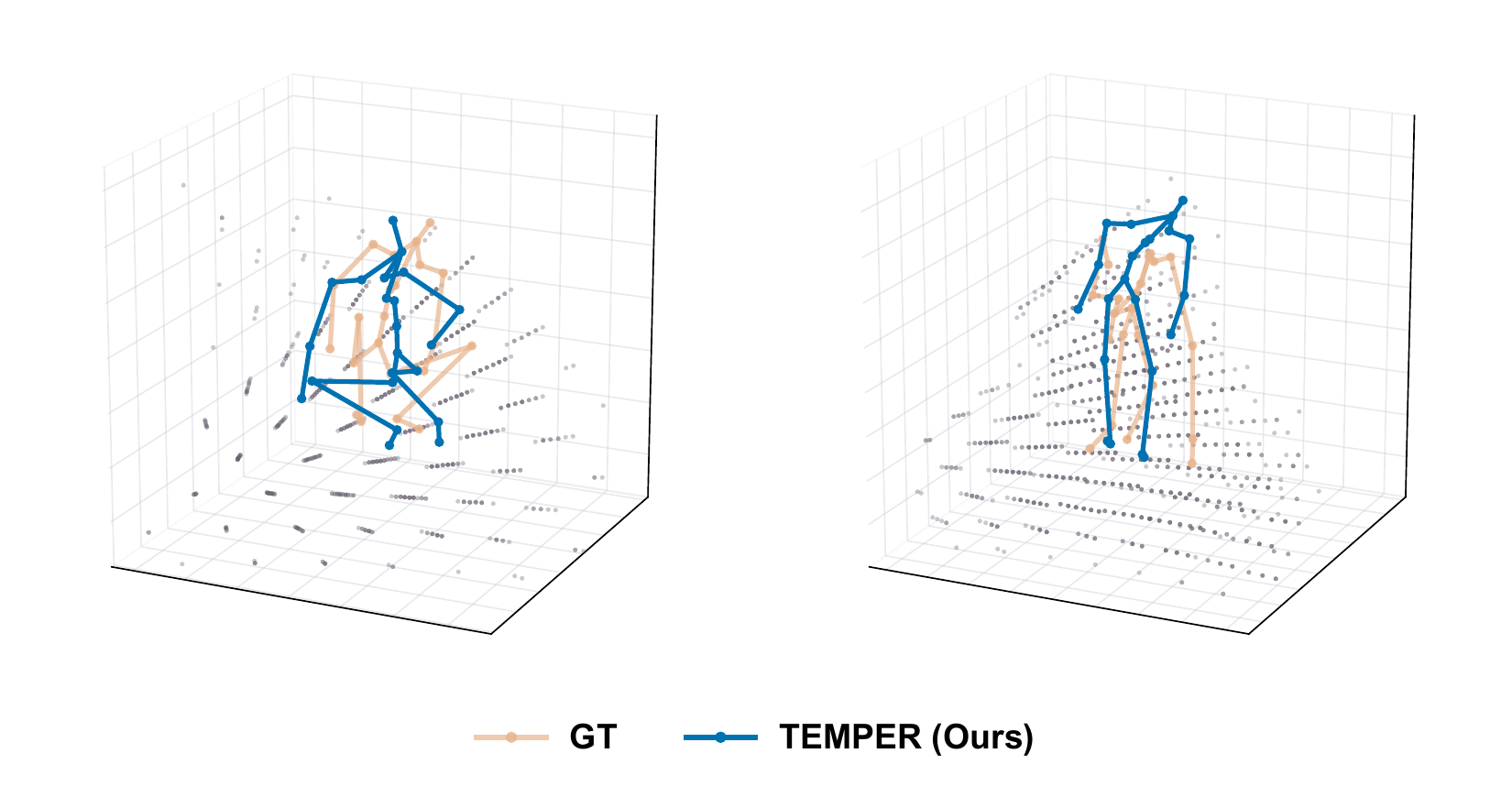}
\end{center}
\vspace{-4.5mm}
\caption{\textbf{Limitations of TEMPER.}
Representative failure cases of extreme poses, with ground-truth poses in orange and TEMPER pose predictions in blue.}
\label{fig:limitation}
\end{figure}

%% file: fig/supp_patch_grouping.tex
\begin{figure*}[t]
    \centering
    \includegraphics[width=\textwidth]{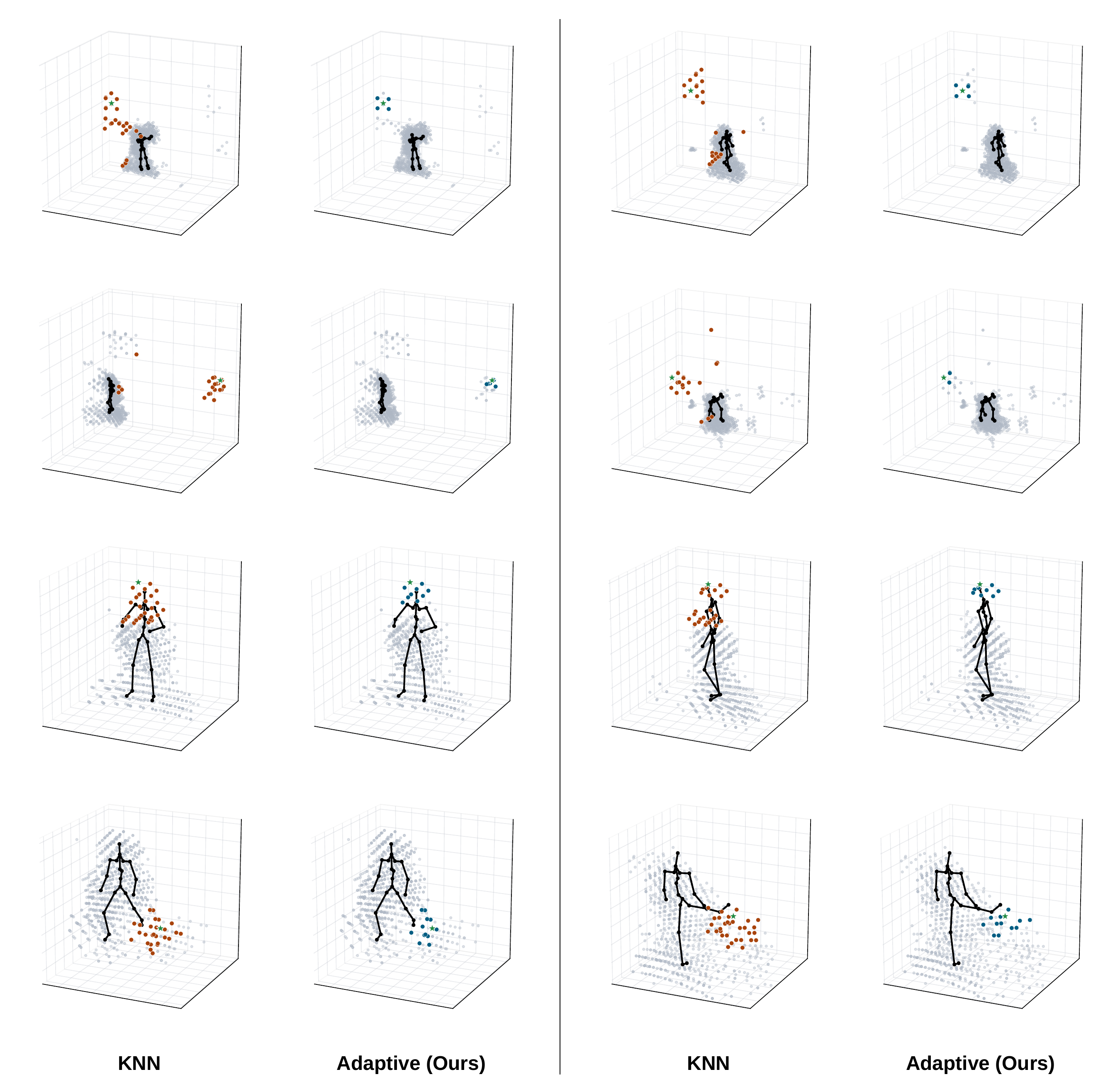}
    \caption{\textbf{Comparison of patch grouping strategies.}
    Each pair shows K-nearest neighbor (KNN) grouping and adaptive grouping using the same patch center.
    Orange and blue points indicate the selected patch members, and green stars mark patch centers.
    Gray points and black skeletons show the input observations and ground truth poses, respectively.
    Adaptive grouping produces more localized patches, reducing connections between distant regions and excessive coverage around individual body parts.}
    \label{fig:supp_patch_visualization}
\end{figure*}

%% file: fig/supp_sota_hpe_qual_m4human.tex
\begin{figure*}[t]
    \centering
    \includegraphics[width=0.8\textwidth]{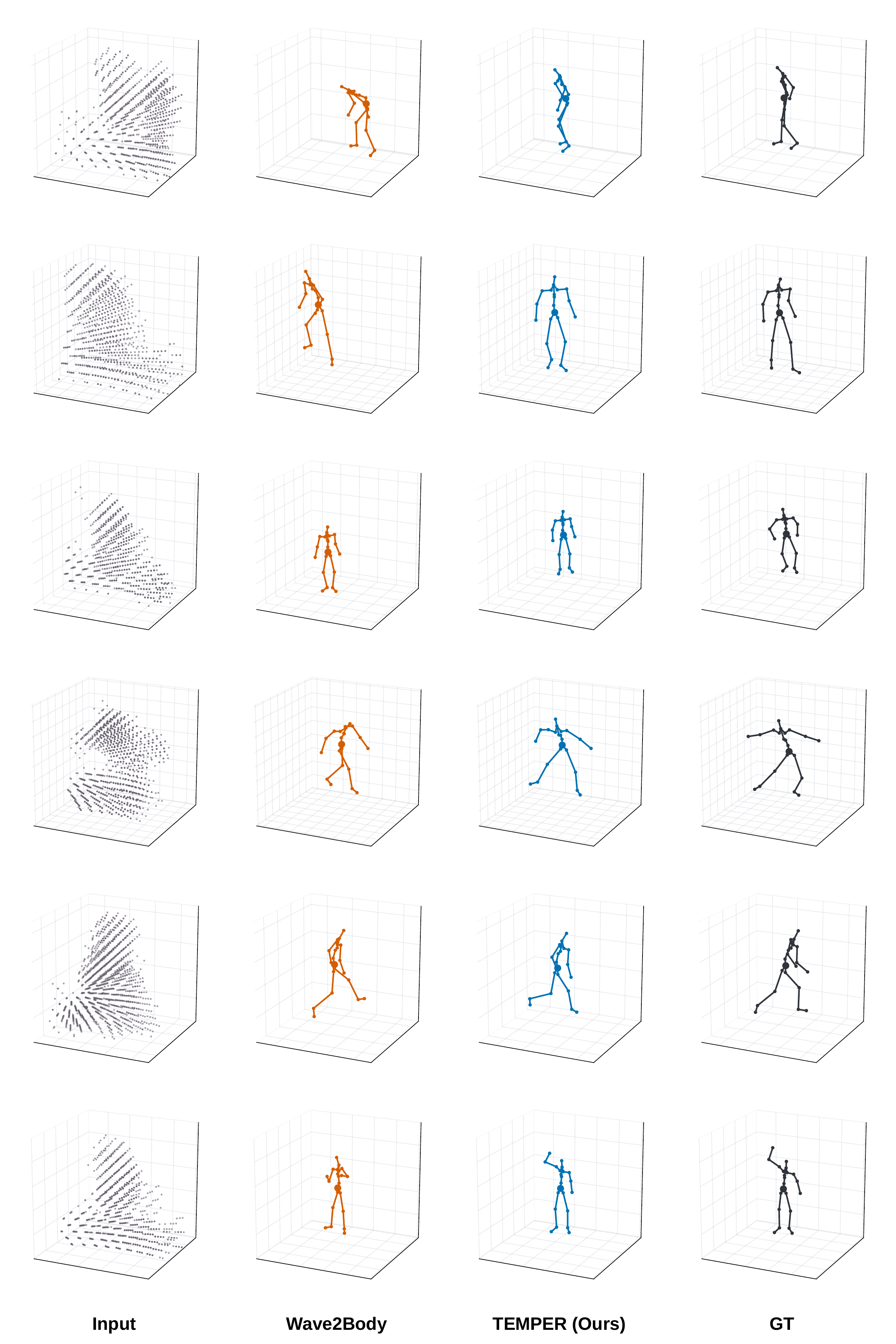}
    \caption{\textbf{Qualitative comparison of 3D human pose estimation with the state-of-the-art method~\cite{liang2026wave2body} on the M4Human~\cite{fan2026m4human} dataset cross-action split.}
    Each row shows input radar point clouds, Wave2Body predictions, TEMPER predictions, and ground truth poses.
    TEMPER better recovers body location and limb configurations in the illustrated examples.}
    \label{fig:supp_qual_s3}
\end{figure*}

%% file: fig/supp_sota_hpe_qual_mmbody.tex
\begin{figure*}[t]
    \centering
    \includegraphics[width=0.8\textwidth]{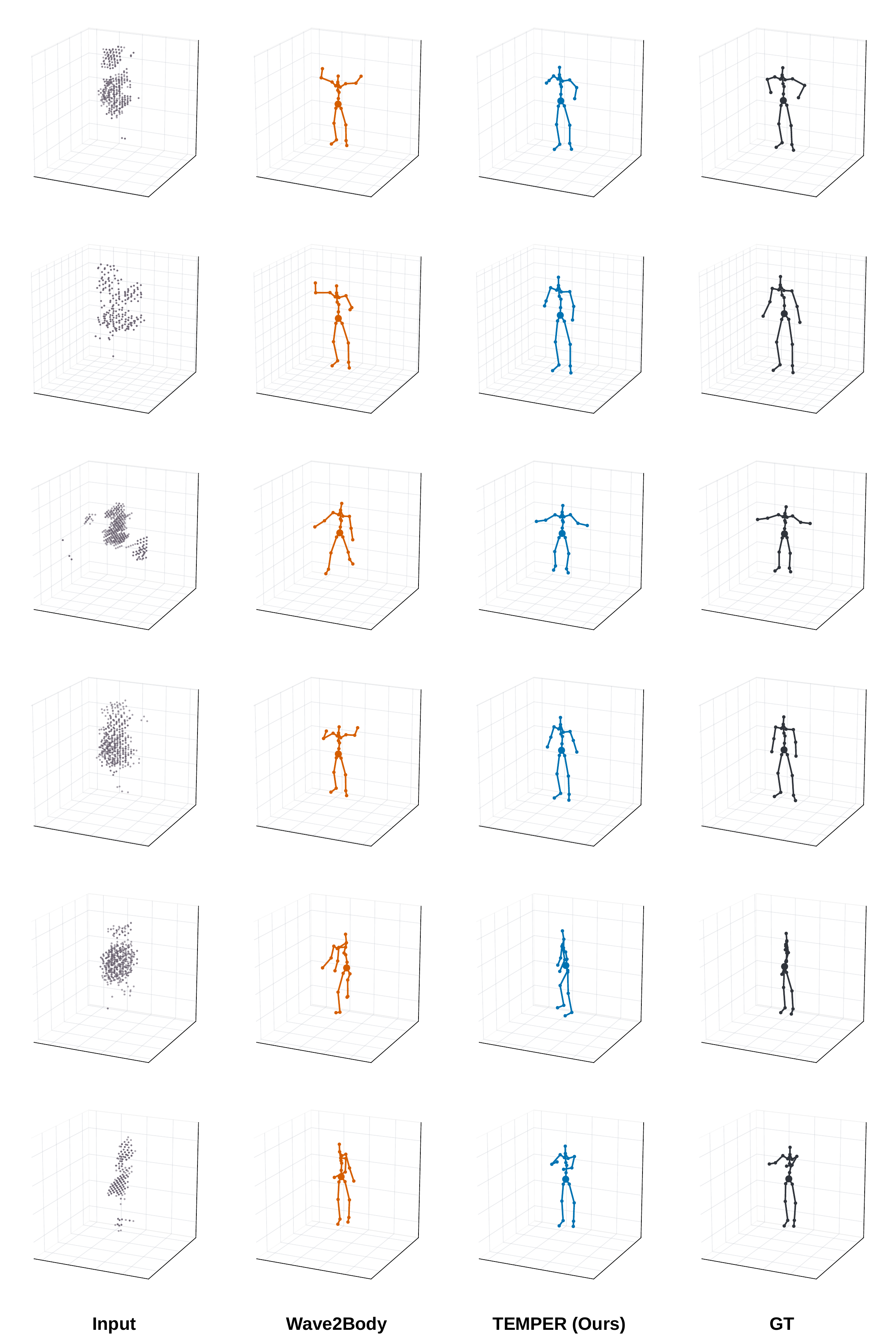}
    \caption{\textbf{Qualitative comparison of 3D human pose estimation with the state-of-the-art method~\cite{liang2026wave2body} on mmBody~\cite{chen2022mmbody} dataset.}
    Each row shows input radar point clouds, Wave2Body predictions, TEMPER predictions, and ground truth poses.
    TEMPER produces poses closer to the ground truth, particularly in arm placement and upper body configuration.}
    \label{fig:supp_qual_mmbody}
\end{figure*}

%% file: sec/7_llm_statement.tex
\section*{LLM Usage Statement}
In this work, ChatGPT was used to assist with text writing and code implementation, and to generate figures or visual materials.
All of them were subsequently reviewed and approved by the authors, while no LLMs were used for reviewer-style feedback, related work, experiments, data preparation, or research ideation.